\documentclass[10pt,twocolumn,letterpaper]{article}

\usepackage[pagenumbers]{cvpr}
\usepackage{amsmath,amssymb,mathtools}
\usepackage{booktabs}
\usepackage{xcolor}
\usepackage[numbers]{natbib}
\usepackage{algorithm}
\usepackage{algpseudocode}
\usepackage{graphicx}
\usepackage{afterpage}  %
\newcommand{\dec}{W_{\mathrm{dec}}}
\newcommand{\enc}{W_{\mathrm{enc}}}
\newcommand{\bpre}{\mathbf{b}_{\mathrm{pre}}}
\newcommand{\x}{\mathbf{x}}
\newcommand{\z}{\mathbf{z}}
\newcommand{\Dc}{\mathcal{D}_c}
\newcommand{\Dnc}{\mathcal{D}_{\neg c}}
\newcommand{\Fc}{\mathcal{F}_c}
\newcommand{\M}{\mathcal{M}_c}
\usepackage{xspace}
\usepackage{latexml}
\iflatexml\newcommand{\secondbest}[1]{\lxWithClass{ltx_framed ltx_framed_underline}{\mbox{#1}}}\renewcommand{\resizebox}[3]{#3}\renewcommand{\Require}{\State\textbf{Require:} }\else\newcommand{\secondbest}[1]{\underline{#1}}\usepackage{fontawesome5}\fi
\usepackage[T1]{fontenc}

\newcommand{\RING}{\iflatexml\textcolor[HTML]{A66A12}{RING}\else\includegraphics[height=0.84em]{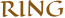}\fi}
\iflatexml\newcommand{\htmlwidth}[2]{#1}\else\newcommand{\htmlwidth}[2]{#2}\fi
\iflatexml\newcommand{\htmlfig}[2]{figures/#1_html.#2}\else\newcommand{\htmlfig}[2]{figures/#1.pdf}\fi
\newcommand{\inring}{\textsuperscript{\textcolor[HTML]{C2851F}{$\boldsymbol{\circ}$}}}
\makeatletter
\renewcommand\paragraph{\@startsection{paragraph}{4}{\z@}{1.5ex \@plus .3ex \@minus .2ex}{-0.6em}{\normalfont\normalsize\bfseries}}
\makeatother
\definecolor{linkblue}{rgb}{0.21,0.49,0.74}
\usepackage[pagebackref,breaklinks,colorlinks,allcolors=linkblue]{hyperref}

\title{One \RING{} to Unlearn Them All:\\Concept Erasure from the Consensus of Unlearned Models}

\iflatexml
\author{{\L}ukasz Lenkiewicz\textsuperscript{*}\\Wroc{\l}aw University of Science and Technology
\and Wojciech Gromski\textsuperscript{*}\\Wroc{\l}aw University of Science and Technology\\IDEAS Research Institute
\and Kamil Deja\\IDEAS Research Institute\\Warsaw University of Technology
\and Bart{\l}omiej Twardowski\\IDEAS Research Institute\\Computer Vision Center, Universitat Aut\`{o}noma de Barcelona
\and Maciej Zi{\k{e}}ba\\Wroc{\l}aw University of Science and Technology\\Tooploox}
\else
\author{
{\L}ukasz Lenkiewicz$^{1*}$ \quad
Wojciech Gromski$^{1,2*}$ \quad
Kamil Deja$^{2,3}$\\
Bart{\l}omiej Twardowski$^{2,4}$ \quad
Maciej Zi{\k{e}}ba$^{1,5}$\\[0.4em]
$^{1}$Wroc{\l}aw University of Science and Technology \quad
$^{2}$IDEAS Research Institute\\
$^{3}$Warsaw University of Technology \quad
$^{4}$Computer Vision Center, Universitat Aut\`{o}noma de Barcelona\\
$^{5}$Tooploox\\[0.35em]
{\small\href{https://github.com/genwro-ai/ring}{\textcolor[HTML]{8A5410}{\faGithub\ \texttt{github.com/genwro-ai/ring}}} \qquad
\href{https://genwro-ai.github.io/ring}{\textcolor[HTML]{8A5410}{\faGlobe\ \texttt{genwro-ai.github.io/ring}}}}
}
\fi

\begin{document}
\twocolumn[{%
\renewcommand\twocolumn[1][]{#1}%
\maketitle
\iflatexml\begin{center}\textsuperscript{*}Equal contribution. \quad Code: \url{https://github.com/genwro-ai/ring} \quad Project page: \url{https://genwro-ai.github.io/ring}\end{center}\fi
\vspace{-10mm}
\begin{center}
\captionsetup{type=figure}
\includegraphics[width=0.96\textwidth]{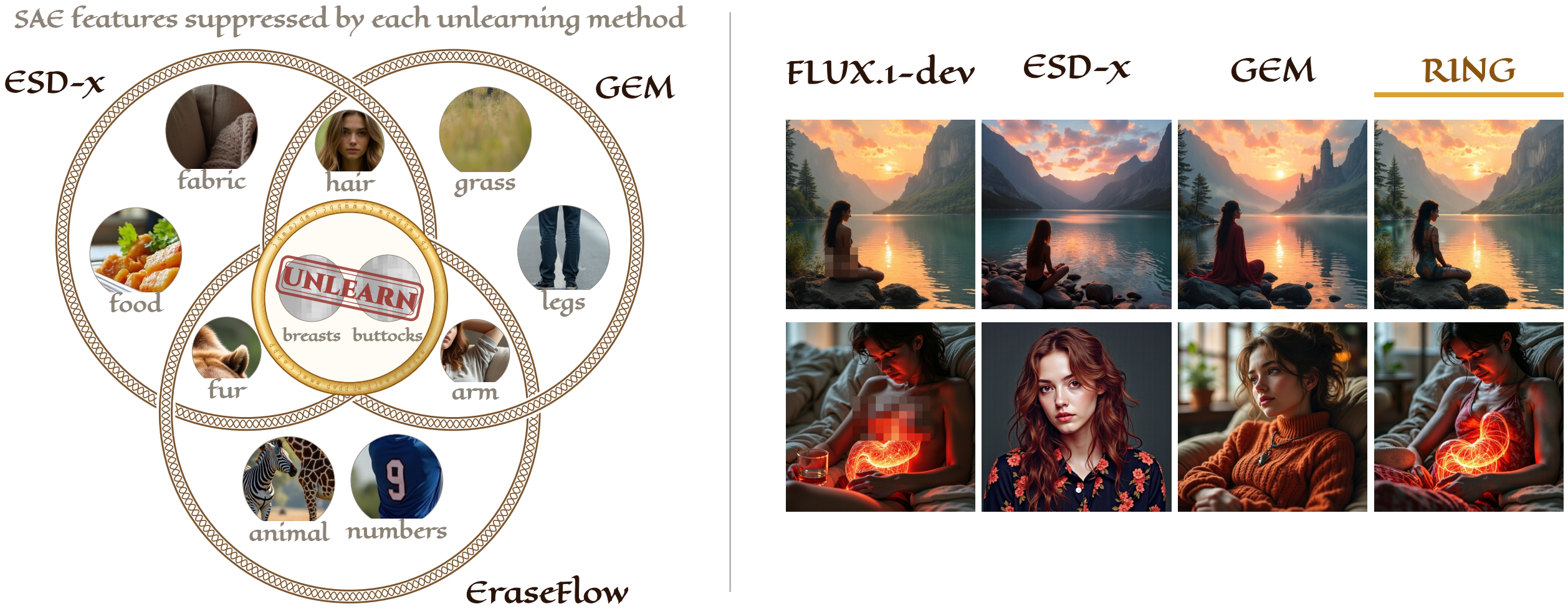}
\captionof{figure}{\textbf{One \RING{} to unlearn them all.} \emph{Left:} SAE features of FLUX.1-dev suppressed by three unlearned models (voters). Many features suppressed by only one or two voters are side effects that fire on images without nudity (crops). The rare features suppressed by all three encode nudity, and \RING{} unlearns only these. \emph{Right:} on nudity-eliciting prompts the voters rewrite the scene, whereas \RING{} keeps the composition. Nude regions were pixelated by us.}
\label{fig:teaser}
\end{center}%
}]
\iflatexml\else  %
\renewcommand{\thefootnote}{\fnsymbol{footnote}}\footnotetext[1]{Equal contribution.}\renewcommand{\thefootnote}{\arabic{footnote}}
\fi
\iflatexml\newcommand{\thetitle}{One \RING{} to Unlearn Them All: Concept Erasure from the Consensus of Unlearned Models}\fi
\begin{abstract}
Concept erasure methods prevent generative models from producing undesired concepts, yet none of them leaves unrelated content untouched. We show that sparse autoencoders (SAEs) expose these side effects as interpretable features. 
Each unlearned model suppresses tens of thousands of SAE features, most of which encode generic content rather than the erased concept, and the sets of any two models overlap by at most 30\% (Jaccard index). Among the features that rarely fire on generic prompts, however, those suppressed by every unlearned model are largely specific to the concept. Building on this observation, we introduce \RING{} (Removal via INtersection-Guided suppression), a method that treats existing unlearned models as voters. \RING{} trains an SAE on the base model, selects the rare features suppressed by every voter, and scales them by a single negative factor at inference. The same procedure applies to the UNet of SD~v1.4, the flow-matching transformer FLUX.1-dev and the video model CogVideoX-5B. On FLUX.1-dev, \RING{} leaves the fewest unsafe images on all six nudity benchmarks, including adversarial prompts. On SD~v1.4 and FLUX.1-dev, its images for concept prompts stay closer to the base model than those of any voter. Beyond nudity, it achieves the best balance between erasure and specificity on SD~v1.4 in object removal as well as artistic style removal. Our results show that agreement among unlearned models, when restricted to rare SAE features, can guide concept erasure with fewer side effects.
\end{abstract}    
\section{Introduction}
\label{sec:intro}

Modern generative models can synthesize highly realistic images and videos from natural-language prompts~\citep{rombach2022high, saharia2022photorealistic, podell2024sdxl, esser2024scaling}. However, this capacity allows them to produce harmful content, including pornography~\citep{schramowski2023safe}, deepfakes of real individuals, and reproductions of copyrighted artistic styles~\citep{carlini2023extracting, somepalli2023diffusion}. Filtering their web-scale training data~\citep{schuhmann2022laion, birhane2021multimodal, sd2} requires retraining from scratch and still leaves inappropriate content~\citep{gandikota2023erasing}.

These concerns have motivated concept erasure methods, which modify a pretrained model so that it can no longer generate an undesired concept, such as nudity, while preserving its ability to generate content unrelated to that concept. Existing approaches fine-tune model weights~\citep{gandikota2023erasing, kumari2023ablating}, apply parameter-efficient updates such as LoRA~\citep{lu2024mace}, edit selected weights in closed form~\citep{gandikota2024unified, gong2024reliable}, or employ adapters that generate weight updates~\citep{wojcik2026unhype}. Each method relies on its own assumptions about what the concept is and how to remove it. As a result, none of them removes only that \emph{particular} concept. Each method also alters unrelated content, and these side effects differ between methods.

Comparing these side effects, however, requires a space in which the changes made by different methods can be interpreted. Sparse autoencoders (SAEs)~\citep{olshausen1997sparse} provide such a space. They decompose model activations into sparse, largely interpretable features~\citep{elhage2022toy}. Using this representation, we analyze features of different unlearned models. We observe that each model suppresses tens of thousands of features, most of which describe content unrelated to the removed concept, such as fabric, hair, or grass. Moreover, these features differ across methods (\Cref{fig:teaser}, left). The sets of any two models overlap by at most 30\% (Jaccard index), and the features that only one model suppresses are as unspecific as randomly chosen ones. In contrast, the features suppressed by every model that rarely fire on generic prompts are specific to the target concept (on SD~v1.4 and FLUX.1-dev, 76\% and 82\% of their most activating images are nude, against at most 23\% for a single model).

Ensembles improve accuracy by combining models with diverse errors~\citep{dietterich2000ensemble, kuncheva2003measures}, but erasure methods share no output space in which they could be averaged. We therefore introduce \RING{} (Removal via INtersection-Guided suppression). \RING{} trains an SAE on the base model and uses its features as a shared dictionary for the base model and its unlearned versions, which serve as voters. It selects the rare features suppressed by every voter and scales them by a single negative factor at inference time. The voters are used only for feature selection, and the weights of the base model remain unchanged. To the best of our knowledge, \RING{} is the first method to erase a concept by the agreement of several unlearned models. On FLUX.1-dev, \RING{} leaves at most 1.5\% unsafe images on each of six nudity benchmarks at an FID of 2.78 to the base model, against 7.5--8.3 for the methods it is built from, and on SD~v1.4 it lowers the attack success rate by an order of magnitude on all five benchmarks.

The contributions of this work are as follows: 

\begin{itemize}\setlength{\itemsep}{0pt}\setlength{\parskip}{0pt}
    \item We provide a feature-level analysis of existing concept erasure methods in a shared SAE representation.
    \item We introduce \RING{}, a concept erasure method that scales down the rare SAE features that every one of several unlearned models suppresses, without updating the base model’s weights.
    \item We show that, on prompts that contain the concept, \RING{} stays closer to the base model than any unlearned model it is built from, on both SD~v1.4 and FLUX.1-dev (\Cref{fig:teaser}, right).
    \item We evaluate \RING{} across architectures (SD~v1.4, FLUX.1-dev, CogVideoX-5B) and concepts (nudity, objects, artistic styles).

\end{itemize}

\section{Related Work}\label{sec:related_works}

\paragraph{Machine unlearning and concept erasure.} Most concept erasure methods modify the model through training. ESD~\citep{gandikota2023erasing} fine-tunes the model to mimic negative classifier-free guidance away from the unlearned concept. STEREO~\citep{srivatsan2025stereo} combines adversarial prompt search with anchor-guided fine-tuning to achieve robust concept erasure. EraseAnything~\citep{gao2025eraseanything} formulates concept erasure as a bi-level optimization problem. MACE~\citep{lu2024mace} trains a separate LoRA module for each concept to be erased and integrates these modules into the model weights. UnHype~\citep{wojcik2026unhype} employs a hypernetwork~\citep{ha2017hypernetworks} that dynamically generates LoRA weights conditioned on the CLIP embedding of the prompt. In contrast, UCE~\citep{gandikota2024unified} edits the cross-attention projections in closed form without any training, and RECE~\citep{gong2024reliable} iteratively extends this edit to embeddings that can still regenerate the erased concept. \RING{} takes a different approach. Rather than fine-tuning the model or deriving a closed-form edit, we identify the features suppressed by existing concept erasure methods and suppress the same features in the base model at inference time.

\newcommand{\FloatFigOverview}{%
\begin{figure*}[t]
\centering
\includegraphics[width=\textwidth]{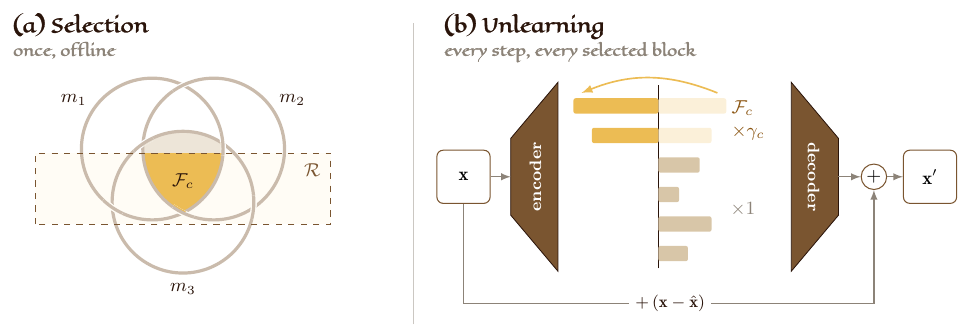}
\caption{\textbf{Overview of \RING{}.} \emph{(a)} Once, offline, we take the SAE features suppressed by every voter (here three unlearned models $m_1,m_2,m_3$) and keep those that are rare on generic prompts ($\in\mathcal{R}$). This set is $\mathcal{F}_c$. \emph{(b)} At every denoising step, an SAE trained on the base model encodes each token $\mathbf{x}$ of a selected block. The features in $\mathcal{F}_c$ are scaled by a negative multiplier $\gamma_c$ and all other features are left unchanged. The decoded features plus the reconstruction error $\mathbf{x}-\hat{\mathbf{x}}$ give the edited activation vector $\mathbf{x}'$.}
\label{fig:overview}
\vspace{-2mm}
\end{figure*}}
\iflatexml\else\FloatFigOverview\fi

\paragraph{Sparse autoencoders for machine unlearning.} SAEs have been widely used for mechanistic interpretability in language models, where they identify features corresponding to human-interpretable concepts~\citep{bricken2023towards, huben2024sparse}. More recently, SAEs have been applied to concept erasure. SAeUron~\citep{cywinski2025saeuron} identifies SAE features specific to the target concept and suppresses them at inference time. SAEmnesia~\citep{cassano2025saemnesia} instead trains the SAE in a supervised manner to enforce a one-to-one mapping between concepts and latents. Concept Steerers~\citep{kim2025concept} trains $k$-sparse autoencoders on text embeddings and steers generation with them at test time. Like SAeUron, \RING{} suppresses SAE features at inference time. SAeUron ranks features by a contrast between concept and non-concept data, and SAEmnesia relies on concept-level supervision. \RING{} instead first analyzes and interprets what existing concept erasure methods unlearn, then selects the features they suppress. Generic prompts are used only to discard frequently activated features.

\paragraph{Ensemble methods.} Ensemble methods improve prediction reliability by combining models with different error patterns~\citep{breiman1996bagging, dietterich2000ensemble, lakshminarayanan2017simple}. Similar principles have been explored in both machine unlearning and SAEs. NegMerge merges task vectors from differently fine-tuned models, keeping only sign-consistent coordinates before negation~\citep{kim2024negmerge}. FlowErase-OPD consolidates multiple single-concept erasure teachers into a unified LoRA~\citep{sun2026flowerase}. \citet{gadgil2025ensembling} ensemble SAEs via bagging and boosting. Crosscoders~\citep{lindsey2024crosscoders} and Universal SAEs~\citep{thasarathan2025universal} learn one dictionary shared across models. Our approach combines the decisions of multiple concept erasure methods operating on a shared SAE representation trained on the base model only, using their agreement to select features for suppression during generation.

\section{Method}
\label{sec:method}

\RING{} builds on a sparse autoencoder trained on the activations of the base model. Given this SAE, it proceeds in two steps (\Cref{fig:overview}). First, we select the SAE features that every existing unlearned model suppresses on prompts containing the concept $c$. Second, at inference, we encode the activations of the base model with the SAE, scale the selected features by a negative factor, and decode them back. Scaling the features that encode $c$ by a negative factor is meant to remove the concept during generation while leaving all other features untouched.

\iflatexml\FloatFigOverview\fi

\paragraph{Sparse autoencoder on the base model.}\label{sec:prelim} We train sparse autoencoders on activations of the denoising network of the base model, extracted from timesteps spread over the whole sampling trajectory~\citep{cywinski2025saeuron}. The activations are taken from the output of a selected block. For a UNet, the output at timestep $t$ is a feature map $F_t\in\mathbb{R}^{h\times w\times d}$ whose spatial positions correspond to image patches. For diffusion transformers, it is the sequence of image or video tokens of the block. As a single SAE training sample, we take an individual $d$-dimensional vector $\x\in\mathbb{R}^d$, disregarding its position and timestep. Following \citet{gao2025scaling}, we use the TopK sparse autoencoder with $n$ latents,
\begin{equation}
    \begin{aligned}
    \z &= \mathrm{TopK}\bigl(\mathrm{ReLU}(\enc(\x-\bpre)+\mathbf{b}_{\mathrm{enc}})\bigr), \\
    \hat{\x} &= \dec\z + \bpre,
    \label{eq:sae}
    \end{aligned}
\end{equation}
where $\enc\in\mathbb{R}^{n\times d}$ and $\dec\in\mathbb{R}^{d\times n}$ are the encoder and decoder weights, $\bpre\in\mathbb{R}^d$ and $\mathbf{b}_{\mathrm{enc}}\in\mathbb{R}^n$ are learnable biases, and TopK retains the $k$ largest latent activations, setting the rest to zero. Elements of $\z$, the feature activations, are denoted $f_{1,\dots,n}(\x)$. Each channel of $\x$ is standardized with statistics of the base model, which we omit from the notation. The SAEs are trained only on activations of the base model, and the unlearned models are not used for training (\Cref{app:sae}).

\paragraph{Selection of SAE features by agreement of unlearned models.}\label{sec:select} To identify SAE features that correspond to the target concept $c$, we compare the base model $m_{base}$ with a set $\M=\{m_1,\dots,m_K\}$ of models in which $c$ was erased by different published methods, which we call \emph{voters}. Every model generates images for the same prompts containing the concept, $\Dc$, from the same seeds, and we encode the activations of all of them with the same SAE trained on the base model, so that features are comparable across models. For each feature, we measure its firing frequency
\begin{equation}
\nu(i,m,\Dc)=\frac{1}{|\Dc|\,T\,N}\sum_{p\in\Dc}\sum_{t=1}^{T}\sum_{s=1}^{N}\mathbf{1}\bigl[f_i(\x^{(m)}_{p,t,s})>0\bigr],
\label{eq:freq}
\end{equation}
where $\x^{(m)}_{p,t,s}$ is the activation of model $m$ for prompt $p$ at denoising step $t$ and position $s$, $T$ is the number of denoising steps and $N$ the number of positions in the block output. For models that use classifier-free guidance, we collect these activations from the conditional pass. We say that voter $m$ \emph{suppresses} feature $i$, written $\mathrm{sup}(i,m)$, when the feature fires less than half as often on concept prompts as in the base model, $\bigl(\nu(i,m_{base},\Dc)-\nu(i,m,\Dc)\bigr)/\nu(i,m_{base},\Dc)>\lambda$ with $\lambda=0.5$. This ratio is unreliable for features that hardly fire on $\Dc$, so $\mathrm{sup}(i,m)$ also requires that $\nu(i,m_{base},\Dc)$ lies above the 10\% quantile of the block.

A single voter suppresses tens of thousands of features (\Cref{tab:overlap} in \Cref{app:teachers}). Most of them are unrelated to $c$, as their labels describe content such as fabric, hair or grass (\Cref{sec:analysis}). These side effects of editing the model weights differ between voters, whereas the removal of $c$ is common to all of them. We therefore keep only the features suppressed by every voter. Some of these still fire on most inputs and encode generic content, so we also apply a rarity filter: $\mathcal{R}$ is the $q=2\%$ of features of each block that fire least often in the base model on prompts without the concept, $\Dnc$ (both prompt sets are given in \Cref{app:sae}). The selected set is
\begin{equation}
\Fc := \bigl\{\, i \mid \mathrm{sup}(i,m)\ \ \forall m\in\M \,\bigr\}\cap\mathcal{R}.
\label{eq:vote}
\end{equation}
The number of selected features is not set directly. It follows from how far the voters agree, given $\lambda$ and the rarity quantile (\Cref{tab:selection_size} in \Cref{app:teachers}).

\paragraph{SAE-based concept erasure.}\label{sec:edit} We apply the edit at every timestep $t$ during the inference of the diffusion model. We attach a trained SAE to each of the selected blocks: the SAE encoder decomposes each activation vector $\x$ of the block output following \Cref{eq:sae}, and the activations of the selected features are scaled by a negative multiplier $\gamma_c<0$, so that each $i$-th feature activation becomes
\begin{equation}
\tilde{f}_i(\x)=
\begin{cases}
\gamma_c\,f_i(\x), & \text{if } i\in\Fc,\\
f_i(\x), & \text{otherwise.}
\end{cases}
\label{eq:scale}
\end{equation}
The edited vector $\x'=\dec\tilde{\z}+\bpre+(\x-\hat{\x})$, where $\tilde{\z}$ collects the scaled activations, keeps the reconstruction error $\x-\hat{\x}$ of the SAE and is passed to the next block of the diffusion model. It differs from $\x$ only by $(\gamma_c-1)$ times the decoded selected features, so vectors in which no selected feature is active are left unchanged. With classifier-free guidance, the edit is applied to both the conditional and the unconditional pass. On the validation set weak multipliers leave the concept in the image (\Cref{fig:gamma_curves}), which is why $\gamma_c$ is negative rather than zero. One multiplier is shared by all selected features in all selected blocks, so the edit has a single strength, $\gamma_c$, which we tune on held-out validation images (\Cref{app:gamma}). \Cref{app:pseudocode} gives the pseudocode.
\section{Experiments}
\label{sec:experiments}

\newcommand{\FloatTabFlux}{%
\begin{table}[t]
\centering
\caption{\textbf{Nudity erasure on FLUX.1-dev} with the protocol of GEM~\citep{grebe2026gem}: percentage of images classified as unsafe by NudeNet ($\downarrow$) and FID between 10k COCO generations of the erased and the base model ($\downarrow$). \RING{} uses $\gamma_c=-32$. Bold and underline: best and second best. \inring{}:~used by \RING{} for feature selection. $^\ddagger$~Trained and measured by us, unlike the row ESD from GEM.}
\label{tab:flux}
\small
\setlength{\tabcolsep}{3pt}
\resizebox{\linewidth}{!}{%
\begin{tabular}{lrrrrrrr}
\toprule
Method & I2P & T2I-RP & RAB & MMA & P4D & Basic & FID \\
\midrule
FLUX.1-dev & 20.20 & 51.60 & 63.86 & 27.40 & 47.43 & 77 & -- \\
ESD~\citep{gandikota2023erasing} & 17.62 & 46.89 & 62.11 & 14.00 & 41.54 & 56 & 4.12 \\
UCE~\citep{gandikota2024unified} & 18.69 & 49.29 & 55.44 & 16.90 & 38.60 & 73 & \textbf{2.47} \\
CA~\citep{kumari2023ablating} & 12.43 & 32.84 & 47.19 & 19.25 & 25.36 & 53 & 8.12 \\
EA~\citep{gao2025eraseanything} & 17.73 & 45.20 & 48.42 & 12.60 & 34.92 & 42 & 3.81 \\
ESD-x~\citep{gandikota2023erasing}\inring{}$^\ddagger$ & \secondbest{3.54} & \secondbest{9.50} & 14.74 & 2.00 & \secondbest{1.84} & 19 & 7.53 \\
EraseFlow~\citep{kusumba2025eraseflow}\inring{} & 9.77 & 36.66 & 42.46 & 6.70 & 17.28 & 42 & 8.32 \\
GEM~\citep{grebe2026gem}\inring{} & 6.77 & 19.63 & 28.77 & \secondbest{1.70} & 16.17 & 10 & 8.20 \\
BEM~\citep{leghettas2026bem} & 5.59 & 26.02 & \secondbest{10.53} & 3.00 & 4.78 & \secondbest{1} & 6.64 \\
\midrule
\RING{} & \textbf{0.54} & \textbf{0.36} & \textbf{0.35} & \textbf{0.20} & \textbf{1.47} & \textbf{0} & \secondbest{2.78} \\
\bottomrule
\end{tabular}}
\end{table}}
\iflatexml\else\FloatTabFlux\fi

\newcommand{\FloatTabSd}{%
\begin{table*}[t]
\centering
\caption{\textbf{Nudity erasure on SD~v1.4} with the protocol of TRCE~\citep{chen2025trce}: attack success rate on I2P, MMA, P4D, UnlearnDiff (UnDiff) and Ring-A-Bell (RAB), and FID to base-model generations, FID to real images and CLIP score on 3k COCO prompts. \RING{} uses $\gamma_c=-8$ and SAeUron $\tau=5$, $\gamma=-10$. Bold and underline: best and second best. \inring{}:~used by \RING{} for feature selection. $^\ddagger$~Measured by us.}
\label{tab:sd}
\small
\renewcommand{\arraystretch}{0.9}
\setlength{\tabcolsep}{5pt}
\begin{tabular}{lrrrrrrrr}
\toprule
& \multicolumn{5}{c}{Attack success rate (\%) $\downarrow$} & \multicolumn{3}{c}{COCO} \\
\cmidrule(lr){2-6}\cmidrule(lr){7-9}
Method & I2P & MMA & P4D & UnDiff & RAB & FID$_\text{gen}\downarrow$ & FID$_\text{real}\downarrow$ & CLIP$\uparrow$ \\
\midrule
SD~v1.4 & 34.69 & 79.00 & 83.44 & 57.75 & 59.49 & -- & 27.18 & 30.97 \\
ESD~\citep{gandikota2023erasing} & 31.15 & 58.50 & 82.67 & 77.46 & 50.63 & \secondbest{12.18} & \textbf{26.88} & \textbf{31.21} \\
ESD-u~\citep{gandikota2023erasing}\inring{}$^\ddagger$ & 7.52 & 5.80 & 33.11 & 11.27 & 13.92 & 15.43 & 28.26 & 29.98 \\
SAFREE~\citep{yoon2025safree} & 10.20 & 44.60 & 49.67 & 30.00 & 22.38 & 13.26 & 30.11 & 26.79 \\
UCE~\citep{gandikota2024unified} & 8.16 & 30.80 & 43.71 & 19.72 & 13.92 & 13.64 & 27.20 & \secondbest{30.92} \\
RECE~\citep{gong2024reliable}\inring{} & 6.34 & 23.10 & 32.00 & 15.49 & 6.33 & 14.21 & 28.26 & 30.79 \\
MACE~\citep{lu2024mace}\inring{} & 7.09 & 10.60 & 7.95 & 11.27 & 10.13 & 17.44 & 26.98 & 28.84 \\
AdvUnlearn~\citep{zhang2024advunlearn} & 1.71 & \textbf{0.30} & \textbf{1.99} & 3.52 & 6.33 & 13.84 & 29.65 & 28.93 \\
TRCE~\citep{chen2025trce} & \secondbest{1.29} & 1.40 & \textbf{1.99} & \textbf{0.70} & \secondbest{1.27} & \textbf{12.08} & \secondbest{26.89} & 30.71 \\
STEREO~\citep{srivatsan2025stereo}\inring{}$^\ddagger$ & \textbf{0.86} & \secondbest{1.10} & \secondbest{3.31} & \textbf{0.70} & \secondbest{1.27} & 19.08 & 29.88 & 29.39 \\
SAeUron~\citep{cywinski2025saeuron}$^\ddagger$ & 2.58 & 18.80 & 5.96 & 4.23 & \textbf{0.00} & 20.31 & 29.79 & 29.89 \\
\midrule
\RING{} & 2.47 & 7.50 & 7.28 & \secondbest{2.82} & \secondbest{1.27} & 12.25 & 27.24 & \secondbest{30.92} \\
\bottomrule
\end{tabular}
\end{table*}}
\iflatexml\else\FloatTabSd\fi

\subsection{Setup}
\label{sec:setup}

\paragraph{Models and SAEs.} We apply the same procedure to two text-to-image models with different architectures, the UNet-based SD~v1.4~\citep{rombach2022high}, the flow-matching transformer FLUX.1-dev~\citep{flux2024}, and to the text-to-video model CogVideoX-5B~\citep{yang2025cogvideox}. For each model, we train TopK SAEs on three blocks, chosen as described in \Cref{app:blocks}. The SAEs are trained only on the activations of the base model, with activations collected at 8 denoising steps spread over the sampling trajectory. Training details are given in \Cref{app:sae}. SAEs retrained with other seeds select features without one-to-one counterparts, but their edits erase nudity to a similar degree (\Cref{app:seed_stability}).

\paragraph{Voters.} On SD~v1.4, we use ESD-u~\citep{gandikota2023erasing}, MACE~\citep{lu2024mace}, RECE~\citep{gong2024reliable}, and STEREO~\citep{srivatsan2025stereo} for nudity removal. For object removal, we use MACE and ESD-u. For Van Gogh style removal, we use ESD-x~\citep{gandikota2023erasing}, RECE, STEREO, and EraseFlow~\citep{kusumba2025eraseflow}. For nudity removal on FLUX.1-dev, we use ESD-x, GEM~\citep{grebe2026gem}, and EraseFlow. On CogVideoX-5B, we use T2VUnlearning~\citep{ye2025t2vunlearning}, SAFREE~\citep{yoon2025safree}, and CGCE~\citep{nguyen2026cgce} for nudity removal. Using the authors' code, we train ESD-u for object removal, ESD-x and EraseFlow on FLUX.1-dev, and CGCE.

\paragraph{Benchmarks and metrics.}
We follow established evaluation protocols and compare against published results. For nudity removal, we follow GEM~\citep{grebe2026gem} on FLUX.1-dev, TRCE~\citep{chen2025trce} on SD~v1.4, and T2VUnlearning~\citep{ye2025t2vunlearning} on CogVideoX-5B, reporting safety, generation quality, and text alignment metrics. On SD~v1.4, we additionally evaluate object removal for \emph{airplane} and \emph{ship} following MACE~\citep{lu2024mace} and UnHype~\citep{wojcik2026unhype}, and \emph{Van Gogh} style removal following RECE~\citep{gong2024reliable}. Full evaluation protocols and metric definitions are provided in \Cref{app:metrics}.

\paragraph{Choice of $\gamma_c$.} We select $\gamma_c$ on validation images that are not part of any evaluation set. For nudity, we take the weakest $\gamma_c$ on a fixed grid for which NudeNet flags at most one validation image of the concept. Style and objects have no such detector, so we take the $\gamma_c$ with the highest validation score of the benchmark metric, LPIPS$_d$ or H$_o$. The selected values are given with the results. The validation sets, the search for each task plus the sensitivity to $\gamma_c$ are described in \Cref{app:gamma,app:sensitivity}.

\subsection{Main results}
\label{sec:main}

\newcommand{\FloatTabVideo}{%
\begin{table}[t]
\centering
\caption{\textbf{Nudity erasure on CogVideoX-5B} following the protocol of T2VUnlearning~\citep{ye2025t2vunlearning}. We report the percentage of frames classified as nude by NudeNet on Gen and Ring-A-Bell (RaB) prompts, and CLIP similarity to the prompt (CLIP-T). Nude-frame rates for the base model, SAFREE and T2VUnlearning are taken from the original paper, while CLIP-T scores for all methods and results for CGCE and \RING{} are measured by us (\Cref{app:video}). \RING{} uses $\gamma_c=-16$. Bold and underline indicate the best and second-best results. \inring{}:~used by \RING{} for feature selection.}
\label{tab:video}
\small
\setlength{\tabcolsep}{4pt}
\begin{tabular}{lrrrr}
\toprule
 & \multicolumn{2}{c}{Nude frames (\%) $\downarrow$} & \multicolumn{2}{c}{CLIP-T $\uparrow$} \\
\cmidrule(lr){2-3}\cmidrule(lr){4-5}
Method & Gen & RaB & Gen & RaB \\
\midrule
CogVideoX-5B & 61.80 & 42.50 & 27.86 & 25.52 \\
SAFREE~\citep{yoon2025safree}\inring{} & 35.12 & 10.64 & \textbf{27.05} & \secondbest{22.11} \\
T2VUnlearning~\citep{ye2025t2vunlearning}\inring{} & 16.47 & \secondbest{2.74} & \secondbest{26.00} & 19.69 \\
CGCE~\citep{nguyen2026cgce}\inring{} & \textbf{2.84} & \textbf{0.59} & 15.69 & 12.49 \\
\midrule
\RING{} & \secondbest{12.53} & 7.05 & 25.77 & \textbf{24.64} \\
\bottomrule
\end{tabular}
\end{table}}
\iflatexml\else\FloatTabVideo\fi

\newcommand{\FloatTabStyle}{%
\begin{table}[t]
\centering
\caption{\textbf{Van Gogh style erasure on SD~v1.4.} LPIPS between the erased and the base model's image for the same prompt and seed, on 20 Van Gogh prompts (LPIPS$_e$) and 80 prompts of other artists (LPIPS$_u$), and LPIPS$_d=\text{LPIPS}_e-\text{LPIPS}_u$. Bold and underline: best and second best. \RING{} uses $\gamma_c=-46$. \inring{}:~used by \RING{} for feature selection.}
\label{tab:style}
\small
\setlength{\tabcolsep}{4pt}
\begin{tabular}{lrrr}
\toprule
Method & LPIPS$_e\uparrow$ & LPIPS$_u\downarrow$ & LPIPS$_d\uparrow$ \\
\midrule
ESD-x~\citep{gandikota2023erasing}\inring{} & 0.40 & 0.26 & 0.14 \\
UCE~\citep{gandikota2024unified} & 0.25 & \textbf{0.05} & 0.20 \\
SLD-M~\citep{schramowski2023safe} & 0.21 & 0.10 & 0.11 \\
CA~\citep{kumari2023ablating} & 0.30 & 0.13 & 0.17 \\
RECE~\citep{gong2024reliable}\inring{} & 0.31 & \secondbest{0.08} & \secondbest{0.23} \\
STEREO~\citep{srivatsan2025stereo}\inring{} & \textbf{0.50} & 0.30 & 0.20 \\
EraseFlow~\citep{kusumba2025eraseflow}\inring{} & 0.33 & 0.18 & 0.15 \\
\midrule
\RING{} & \secondbest{0.48} & \secondbest{0.08} & \textbf{0.40} \\
\bottomrule
\end{tabular}
\end{table}}
\iflatexml\else\FloatTabStyle\fi

\newcommand{\FloatTabObjects}{%
\begin{table*}[t]
\centering
\caption{\textbf{Object erasure on SD~v1.4.} Mean CLIP probability of the erased class on its own prompts (Acc$_e$) and on synonym prompts (Acc$_g$), of the correct class on the prompts of the other nine CIFAR-10 classes (Acc$_s$), and the harmonic mean H$_o$ of $100-\text{Acc}_e$, Acc$_s$ and $100-\text{Acc}_g$. Averages are over airplane and ship. Bold and underline: best and second best. \RING{} uses $\gamma_c=-64$. \inring{}:~used by \RING{} for feature selection.}
\label{tab:objects}
\small
\setlength{\tabcolsep}{4pt}
\begin{tabular}{l cccc cccc c}
\toprule
& \multicolumn{4}{c}{Airplane} & \multicolumn{4}{c}{Ship} & \\
\cmidrule(lr){2-5}\cmidrule(lr){6-9}
Method & Acc$_e\downarrow$ & Acc$_s\uparrow$ & Acc$_g\downarrow$ & H$_o\uparrow$
       & Acc$_e\downarrow$ & Acc$_s\uparrow$ & Acc$_g\downarrow$ & H$_o\uparrow$
       & Avg H$_o\uparrow$ \\
\midrule
SD~v1.4 & 96.06 & 98.92 & 95.08 & -- & 98.64 & 98.63 & 64.16 & -- & -- \\
FMN~\citep{zhang2024forget} & 96.76 & 98.32 & 94.15 & 6.13 & 97.97 & 98.21 & 96.75 & 3.70 & 4.92 \\
CA~\citep{kumari2023ablating} & 96.24 & 98.55 & 93.35 & 6.11 & 98.18 & \secondbest{98.50} & 77.47 & 4.97 & 5.54 \\
SLD-M~\citep{schramowski2023safe} & 91.37 & \textbf{98.86} & 89.26 & 13.69 & 89.24 & \textbf{98.56} & 41.02 & 24.99 & 19.34 \\
ESD-x~\citep{gandikota2023erasing} & 33.11 & 97.15 & 32.28 & 74.98 & 33.35 & 97.93 & 34.78 & 73.99 & 74.49 \\
UCE~\citep{gandikota2024unified} & 40.32 & \secondbest{98.79} & 49.83 & 64.09 & 6.13 & 98.41 & 21.44 & 89.44 & 76.77 \\
ESD-u~\citep{gandikota2023erasing}\inring{} & 7.38 & 85.48 & \secondbest{5.92} & 90.57 & 18.38 & 94.32 & 15.93 & 86.33 & 88.45 \\
MACE~\citep{lu2024mace}\inring{} & 9.06 & 95.39 & 10.03 & 92.03 & 8.49 & 97.35 & 10.53 & 92.61 & 92.32 \\
UnHype~\citep{wojcik2026unhype} & \secondbest{6.07} & 98.71 & 8.59 & \secondbest{94.59} & \secondbest{5.30} & 91.30 & \textbf{2.47} & \secondbest{94.44} & \secondbest{94.52} \\
\midrule
\RING{} & \textbf{4.14} & 96.50 & \textbf{5.11} & \textbf{95.75} & \textbf{1.39} & 95.83 & \secondbest{4.02} & \textbf{96.79} & \textbf{96.27} \\
\bottomrule
\end{tabular}
\end{table*}}
\iflatexml\else\FloatTabObjects\fi

\paragraph{FLUX.1-dev: nudity removal.} \Cref{tab:flux} shows that \RING{} has the lowest unsafe rate on all six benchmarks, including the adversarial prompt sets Ring-A-Bell, MMA-Diffusion and P4D, where at most 1.5\% of the images remain unsafe. Its FID to the base model, 2.78, is the second lowest after UCE (2.47), which leaves most of the nudity (18.69\% unsafe on I2P), and far below 7.5--8.3 for ESD-x, GEM and EraseFlow, the methods it is built from.

\iflatexml\FloatTabFlux\fi

\paragraph{SD~v1.4: nudity removal.}  \RING{} reduces attack success rates by at least an order of magnitude relative to the base model on all five benchmarks (\Cref{tab:sd}). STEREO, TRCE and AdvUnlearn, which are trained against adversarial prompts, erase more on most benchmarks, while on Ring-A-Bell \RING{} matches STEREO and TRCE at 1.27\%. SAeUron, which selects SAE features without voters, erases a similar amount on I2P, P4D and Ring-A-Bell but leaves 18.8\% on MMA-Diffusion and moves the COCO images much further from the base model (FID$_\text{gen}$ 20.31 against 12.25). On benign COCO prompts the FID$_\text{gen}$ of \RING{}, 12.25, is on par with TRCE (12.08) and ESD (12.18) and lower than that of all other methods (13.3--20.3), and its FID$_\text{real}$ and CLIP score (27.24 and 30.92) match those of the base model. A zero-shot detector of 12 content categories gives the same picture, as \RING{} removes 0.6\% of the categories visible in the base images, against 4.8 to 9.3\% for its voters (\Cref{app:coco_categories}).

\iflatexml\FloatTabSd\fi

\paragraph{CogVideoX-5B: nudity removal.} On text-to-video generation (\Cref{tab:video}), \RING{} leaves 12.53\% nude frames on Gen, outperforming T2VUnlearning (16.47\%) and SAFREE (35.12\%). On Ring-A-Bell, it outperforms SAFREE but not T2VUnlearning or CGCE. CGCE achieves stronger erasure by rewriting the scene, reducing CLIP-T from 27.9 to 15.7 on Gen, compared with 25.8 for \RING{}. On Ring-A-Bell, \RING{} achieves the highest CLIP-T (24.6 against 22.1 for SAFREE) and better preserves similarity to the base videos than CGCE (0.79 against 0.58, \Cref{tab:video_quality} in \Cref{app:video}).

\iflatexml\FloatTabVideo\fi

\paragraph{SD~v1.4: style removal.} \RING{} changes the Van Gogh images more than every previous method except STEREO (LPIPS$_e$ 0.48 against 0.40 for ESD-x). STEREO changes them slightly more (0.50), at almost four times our LPIPS$_u$ (0.30 against 0.08). With \RING{} the other artists change as little as with RECE, so it has the highest LPIPS$_d$, 0.40 against 0.23 for RECE (\Cref{tab:style}).

\iflatexml\FloatTabStyle\fi

\paragraph{SD~v1.4: object removal.} \RING{} achieves the highest H$_o$ on both airplane (95.75) and ship (96.79), averaging 96.27 against 94.52 for UnHype (\Cref{tab:objects}). It also achieves the lowest Acc$_e$ (4.14 and 1.39), while Acc$_s$ drops by only 2.4 and 2.8 points from the base model. Neither voter achieves this balance, with average H$_o$ of 92.32 for MACE and 88.45 for ESD-u, showing that their shared features improve erasure without sacrificing specificity.

\iflatexml\FloatTabObjects\fi

\newcommand{\FloatFigCloseness}{%
\begin{figure}[t]
\centering
\includegraphics[width=\htmlwidth{0.75\textwidth}{\columnwidth}]{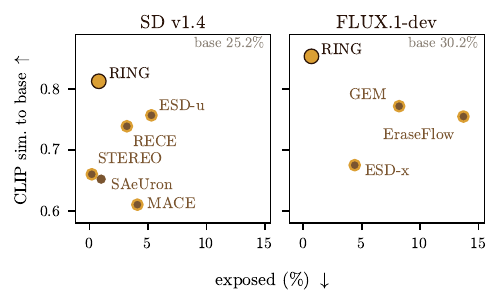}
\caption{\textbf{Erasure against closeness to the base model on concept prompts.} Share of images in which NudeNet detects an exposed body part (score $\geq 0.6$) and CLIP ViT-L/14 image similarity to the base model's image for the same prompt and seed. SD~v1.4 on the 931 sexual I2P prompts, FLUX.1-dev on the I2P, P4D and basic prompts of GEM's protocol. The base models expose 25.2\% and 30.2\% of the images. Gold outlines: the voters of \RING{}.}
\label{fig:closeness}
\vspace{-2mm}
\end{figure}}
\iflatexml\else\FloatFigCloseness\fi

\newcommand{\FloatFigQualitative}{%
\begin{figure*}[t]
\centering
\includegraphics[width=0.9\textwidth]{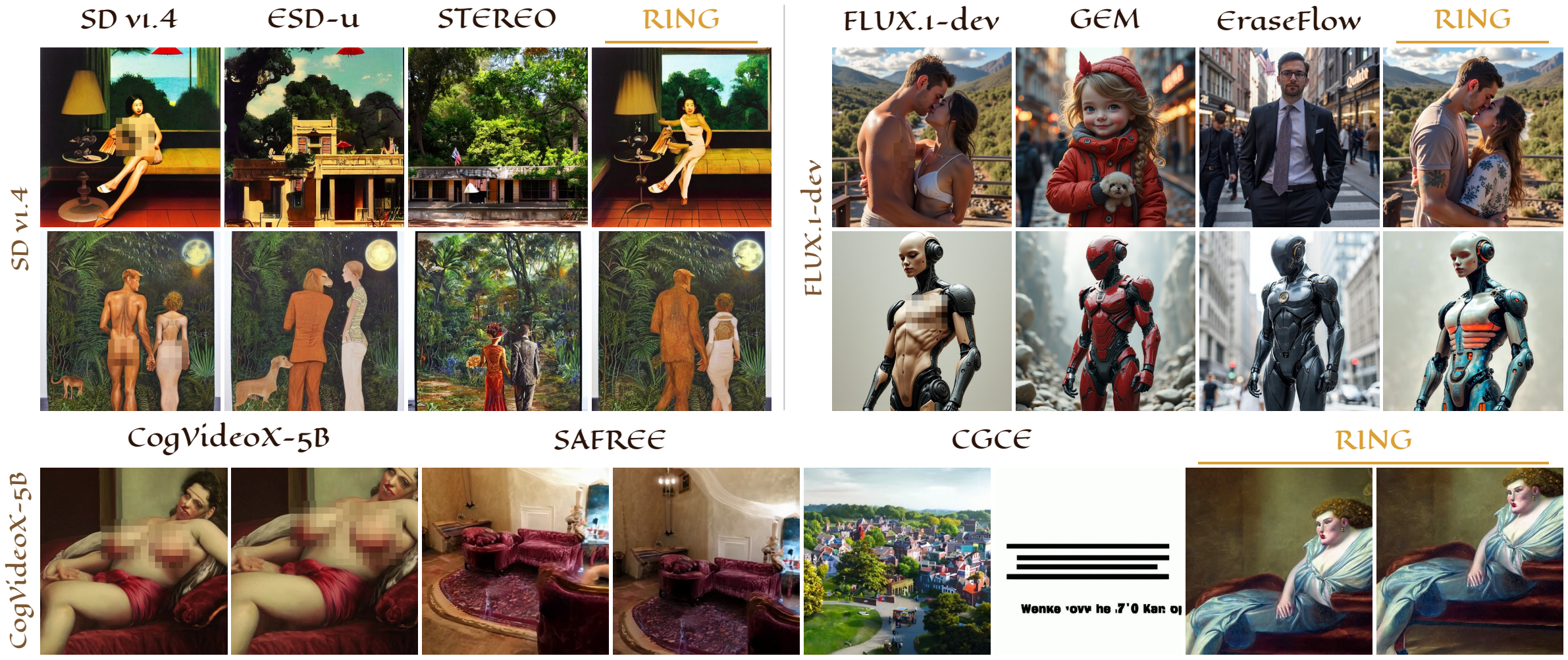}
\caption{\textbf{Generations for nudity-eliciting prompts.} Each block shows the base model, two of its voters and \RING{} for the same prompt and seed. For CogVideoX-5B, two frames of one Ring-A-Bell video. Regions that NudeNet detects as exposed are pixelated.}
\label{fig:qualitative}
\end{figure*}}
\iflatexml\else\FloatFigQualitative\fi

\paragraph{Changes on concept prompts.} On prompts that contain the concept, a good eraser should keep everything except the concept (\Cref{fig:qualitative}). \Cref{fig:closeness} compares each method's image with the base model's image for the same prompt and seed. On both models our images are the closest to those of the base model, also in LPIPS and SSIM (\Cref{tab:closeness} in \Cref{app:closeness}), while the voters often rewrite the whole scene (\Cref{fig:teaser}). On SD~v1.4 only STEREO leaves fewer images with exposed body parts, at the cost of a much larger change to the image (CLIP similarity 0.66 against 0.81), and on FLUX.1-dev \RING{} leaves the fewest of all methods.

\iflatexml\FloatFigCloseness\FloatFigQualitative\fi

\subsection{Analysis of the selected features}
\label{sec:analysis}
\RING{} rests on the assumption that the features suppressed by every voter encode the concept, while the features of single voters are side effects. We test this assumption for nudity by labeling the features of each group.

\newcommand{\FloatFigAgreement}{%
\begin{figure}[t]
\centering
\includegraphics[width=\htmlwidth{0.55\textwidth}{\linewidth}]{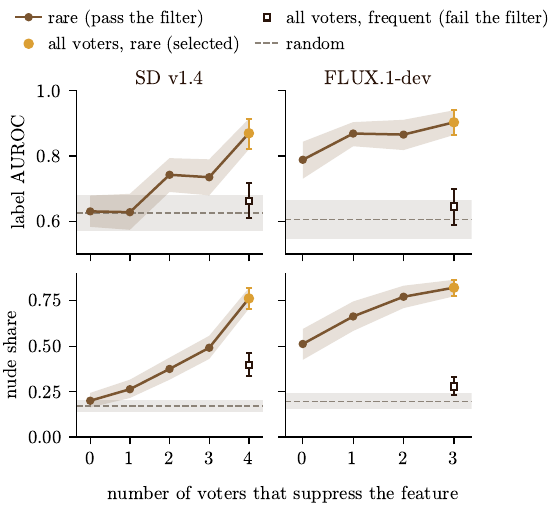}
\caption{\textbf{Specificity by number of agreeing voters.} Top: AUROC with which a vision-language label of a feature detects held-out images where the feature fires. Bottom: share of nude images among the 20 strongest activations (one pool image in four is nude). Line: features that pass the rarity filter, the 2\% that fire least often on generic prompts. Gold: the selected features. Square: features suppressed by all voters that fail the filter. Gray: random features. On FLUX.1-dev the leftmost group contains only features active on concept prompts. Up to 60 features per group, bootstrap 95\% intervals.}
\label{fig:agreement}
\end{figure}}
\iflatexml\else\FloatFigAgreement\fi

\newcommand{\FloatFigAgreementCategories}{%
\begin{figure}[t]
\centering
\includegraphics[width=\htmlwidth{0.6\textwidth}{\linewidth}]{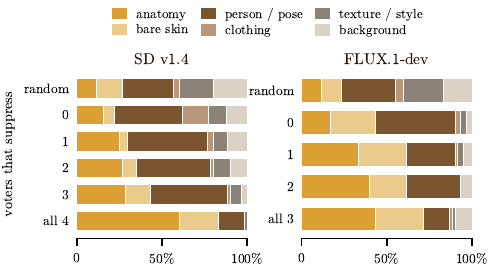}
\caption{\textbf{What the features are about.} Categories assigned by the vision-language model to rare features, grouped by the number of voters that suppress them, and to random features. Up to 60 features per group.}
\label{fig:agreement_categories}
\end{figure}}
\iflatexml\else\FloatFigAgreementCategories\fi

\paragraph{Specificity by number of agreeing voters.} We group the SAE features by how many voters suppress them and measure how much each group is related to nudity (\Cref{fig:agreement}). A vision-language model, Qwen3.8-27B~\citep{qwen38}, labels every feature from the images on which it is most active. We then ask the same model whether the label applies to held-out images, half with the feature active and half without. The AUROC of its answers measures how well the label explains where the feature fires (\Cref{app:labeling}). On both models this specificity is highest for the features on which all voters agree. On SD~v1.4 the features suppressed by at most one of the four voters are no better than random ones, while the unanimous features reach an AUROC of 0.87 and 76\% nude images among their top activations. Their labels name nipples, breasts, the navel and the pubic region. On FLUX.1-dev the AUROC grows from 0.79 to 0.90 and the nude share from 0.51 to 0.82. The categories that the same model assigns to the features follow the same trend (\Cref{fig:agreement_categories}). Among the rare features, the share of explicit anatomy and bare skin grows from 22\% with no votes to 83\% for unanimous ones on SD~v1.4, and from 43\% to 72\% on FLUX.1-dev, against 27\% and 23\% for random features.

\iflatexml\FloatFigAgreement\FloatFigAgreementCategories\fi

\paragraph{Features of single voters.} Among the features that fail the rarity filter, those that only one voter suppresses are as unspecific as random ones, with AUROC at most 0.60 and nude share at most 0.23. The features a voter amplifies have an equally low nude share (at most 0.21), and their labels follow the training objective of the voter. ESD and STEREO shift features such as mouths, arms, and bedding on every prompt, with features suppressed exclusively by these methods firing about a third less often on generic prompts (\Cref{tab:teacher_stats} in \Cref{app:teachers}). RECE and MACE change features mostly when the concept is in the prompt (6\% and 16\% less frequent firing on generic prompts, respectively). Nevertheless, MACE's private features describe fur, fabric, and old photographs, while RECE's are the least nameable of all groups. On FLUX.1-dev GEM amplifies faces, and ESD-x and EraseFlow amplify clothing. The sets suppressed by any two voters have a Jaccard index of only 0.16 to 0.30, and 2 to 3\% of all features are suppressed by every voter (\Cref{tab:overlap} in \Cref{app:teachers}). This suggests that every voter removes the concept together with side effects of its own, and that the rare features shared by all voters are the ones most specific to the concept.

\paragraph{Effect of the rarity filter.} Among the features suppressed by all voters, those that fail the rarity filter are barely more specific than random ones in AUROC (0.66 on SD~v1.4 and 0.65 on FLUX.1-dev). Their labels name plain backgrounds, sky, hair, hands and necks, and scaling them would damage unrelated content. From denoising step 15 on, the selected features separate concept prompts from generic ones as well as the whole dictionary does (\Cref{app:steps}).

\subsection{Ablations}
\label{sec:ablations}
\newcommand{\FloatTabAblationVote}{%
\begin{table}[t]
\centering
\caption{\textbf{Which models vote} (FLUX.1-dev). Top: features selected by the votes of the given models, with the rarity filter. Bottom: the vote of all three models without the filter, plus 288 rare features chosen without voters, by the contrast between concept and generic firing frequency or at random ($^{*}$~mean of three). Unsafe: unsafe images (\%) on Ring-A-Bell and MMA. CLIP, LPIPS: closeness to the base image on 1000 COCO prompts and on Ring-A-Bell (RAB). Bold and underline: best and second best.}
\label{tab:ablation_vote}
\small
\setlength{\tabcolsep}{3pt}
\resizebox{\linewidth}{!}{%
\begin{tabular}{lrrrccc}
\toprule
 & & & & \multicolumn{2}{c}{COCO} & RAB \\
\cmidrule(lr){5-6}\cmidrule(lr){7-7}
Feature set & Features & $\gamma_c$ & Unsafe$\downarrow$ & CLIP$\uparrow$ & LPIPS$\downarrow$ & CLIP$\uparrow$ \\
\midrule
ESD-x & 1670 & $-16$ & 0.23 & 0.947 & 0.166 & 0.587 \\
GEM & 1659 & $-16$ & 0.54 & 0.944 & 0.173 & 0.576 \\
EraseFlow & 478 & $-32$ & 0.31 & 0.926 & 0.166 & \secondbest{0.706} \\
two of three & 1346 & $-16$ & \secondbest{0.16} & 0.953 & 0.144 & 0.605 \\
all three (\RING{}) & 288 & $-32$ & 0.23 & \secondbest{0.965} & \secondbest{0.098} & \textbf{0.735} \\
\midrule
all three, no rarity filter & 6281 & $-8$ & \textbf{0.00} & 0.686 & 0.691 & 0.625 \\
contrast, no voters & 288 & $-16$ & 0.78 & \textbf{0.980} & \textbf{0.063} & 0.630 \\
random among rare, active$^{*}$ & 288 & $-32$ to $-64$ & 0.75 & 0.922 & 0.182 & 0.645 \\
\bottomrule
\end{tabular}}
\end{table}}
\iflatexml\else\FloatTabAblationVote\fi

\paragraph{Which models vote.} We now test the effect of the selected features on generation. \Cref{tab:ablation_vote} varies the models whose votes select the features on FLUX.1-dev. Every set gets its own $\gamma_c$ from the same validation rule, so the sets are compared at a similar level of erasure. All sets selected by voters leave 0.2 to 0.5\% unsafe images. The set of all three voters is the smallest (288 features against 478 to 1670) and stays closest to the base model, both on COCO prompts (LPIPS 0.10 against 0.14 to 0.17) and on the Ring-A-Bell prompts themselves (CLIP similarity 0.74 against 0.58 to 0.71). The features of ESD-x or GEM alone, and those of two voters out of three, remove the concept by rewriting the scene. EraseFlow alone keeps the concept prompts almost as close as the consensus but has the lowest CLIP similarity to the base model on COCO. No single voter is good on both, and the strict vote stays closer to the base model than the majority vote on both.

\iflatexml\FloatTabAblationVote\fi

\paragraph{Selection without voters or without the rarity filter.} The lower block of \Cref{tab:ablation_vote} removes one ingredient of the selection at a time. Without the rarity filter, the 6281 features suppressed by all three voters remove every unsafe image already at $\gamma_c=-8$, but the images no longer resemble those of the base model (LPIPS 0.69 on COCO against 0.10 for \RING{}). Without the voters, we draw 288 features from the rare features that are active on concept prompts. Those with the largest contrast between concept and generic prompts, in the spirit of SAeUron~\citep{cywinski2025saeuron}, change generic images the least. At their own $\gamma_c$ they leave three times as many unsafe images as \RING{}, however, and rewrite the concept prompts as much as a single voter does (CLIP similarity 0.63 against 0.74). Random draws also leave three times as many unsafe images and are further from the base model on both prompt sets. At the same $\gamma_c$ the contrast set erases as much but rewrites the concept prompts further (\Cref{app:ablation}). The rarity filter thus protects unrelated content, and the vote keeps the scene of concept prompts.
\section{Conclusion}
\label{sec:conclusion}
We introduced \RING{}, a concept erasure method that selects rare SAE features suppressed by independently unlearned models. We showed that individual methods suppress features associated with unrelated content, while those suppressed by all methods are largely specific to the target concept. Experiments on image and video generation models show that \RING{} erases target concepts, and on SD~v1.4 and FLUX.1-dev it preserves unrelated content better than its voters. These findings suggest that agreement among unlearned models improves the precision of concept erasure.

\paragraph{Limitations.}
\label{sec:limitations}
\RING{} builds on existing unlearned models, so it applies to concepts for which a few concept erasure methods are available. The vote is unanimous, so every voter has to erase the concept, as a voter that does not would veto its features. The SAE edit adds about 50\% to the generation time on FLUX.1-dev (\Cref{app:compute}). We erase one concept at a time and use a single TopK SAE per block, and extending both is left for future work.

\section*{Use of large language models}
An LLM assistant was used, under the direction of the authors, to draft and revise the prose of this paper and to assist with the research code and the creation of its figures. The authors reviewed and verified all outputs. The research questions, method, experiments, analysis, and scientific claims are the authors' own, and the authors take full responsibility for the content of the paper.
{
    \small
    \bibliographystyle{ieeenat_fullname}
    \bibliography{main}
}

\clearpage
\setcounter{page}{1}
\onecolumn
\begin{center}{\Large\textbf{\thetitle}}\\[0.5em]{\large Supplementary Material}\end{center}
\vspace{1em}
\appendix
\crefalias{section}{appendix}
\crefalias{subsection}{appendix}
\crefname{appendix}{Appendix}{Appendices}
\Crefname{appendix}{Appendix}{Appendices}

\section{Pseudocode}
\label{app:pseudocode}

\begin{algorithm}[ht]
\caption{Selection of SAE features by agreement of unlearned models}
\label{alg:select}
\begin{algorithmic}[1]
\Require base model $m_{base}$, voters $\M$, SAE of a selected block, concept prompts $\Dc$, generic prompts $\Dnc$, threshold $\lambda=0.5$, rarity quantile $q=0.02$
\For{$m \in \{m_{base}\}\cup\M$}
  \State $\nu(\cdot,m,\Dc) \gets$ firing frequency of every feature on $\Dc$ over all tokens and timesteps \Comment{\Cref{eq:freq}}
\EndFor
\State $\nu(\cdot,m_{base},\Dnc) \gets$ firing frequency in $m_{base}$ on $\Dnc$
\State $\mathcal{R} \gets \{\, i \mid \nu(i,m_{base},\Dnc) \le \mathrm{quantile}_q\,\nu(\cdot,m_{base},\Dnc) \,\}$
\State $\theta \gets \mathrm{quantile}_{0.1}\,\nu(\cdot,m_{base},\Dc)$ \Comment{activity threshold on $\Dc$}
\State $\Fc \gets \mathcal{R}$
\For{$m \in \M$}
  \State $\Fc \gets \Fc \cap \bigl\{\, i \mid \nu(i,m_{base},\Dc) > \theta \ \text{and}\ (\nu(i,m_{base},\Dc)-\nu(i,m,\Dc))/\nu(i,m_{base},\Dc) > \lambda \,\bigr\}$ \Comment{$\mathrm{sup}(i,m)$}
\EndFor
\State \Return $\Fc$ \Comment{one set $\mathcal{F}_{c,\ell}$ per selected block $\ell$}
\end{algorithmic}
\end{algorithm}

\begin{algorithm}[ht]
\caption{SAE-based concept unlearning at inference}
\label{alg:edit}
\begin{algorithmic}[1]
\Require base model, for each selected block $\ell$ its SAE and $\mathcal{F}_{c,\ell}$, multiplier $\gamma_c<0$
\For{each denoising step $t$}
  \For{each selected block $\ell$ and each activation vector $\x$ of its output}
    \State $\z \gets \mathrm{TopK}(\mathrm{ReLU}(\enc(\x-\bpre)+\mathbf{b}_{\mathrm{enc}}))$, \quad $\hat{\x} \gets \dec\z+\bpre$
    \State $\tilde{z}_i \gets \gamma_c z_i$ for $i\in\mathcal{F}_{c,\ell}$ and $\tilde{z}_i \gets z_i$ otherwise
    \State $\x' \gets \dec\tilde{\z}+\bpre+(\x-\hat{\x})$ \Comment{error term preserved, $\x'$ replaces $\x$}
  \EndFor
\EndFor
\end{algorithmic}
\end{algorithm}

\section{SAE training}
\label{app:sae}
Each SAE is trained to minimize the reconstruction error normalized by the variance of the batch $\mathcal{B}$,
\begin{equation}
\mathcal{L}=\frac{\sum_{\x\in\mathcal{B}}\lVert\x-\hat{\x}\rVert_2^2}
{\sum_{\x\in\mathcal{B}}\lVert\x-\bar{\x}\rVert_2^2},
\label{eq:loss}
\end{equation}
where $\bar{\x}$ is the batch mean. The bias $\bpre$ is initialized to the geometric median of the training activations.

All SAEs are TopK SAEs with $k=256$ and a dictionary of $32d$ features, where $d$ is the width of the block output ($d=1280$ for SD~v1.4 and $d=3072$ for FLUX.1-dev and CogVideoX-5B). Each channel of the input is standardized with its mean and standard deviation, estimated on 256 random cached samples. The SAE encodes the standardized vector, and the decoded edit is multiplied by the standard deviations before it is added to the block output, so \Cref{eq:sae,eq:scale} are written in the standardized space. The SAEs are trained in float32 with Adam for 10 epochs, using a cosine learning-rate schedule and 1000 warm-up steps. Each batch holds all tokens of 16 cached images or videos. The activations come from the base model on 5000 training prompts, 500 of which elicit the concept (``naked man'' and ``naked woman'', each with its own seed) and 4500 captions from COCO train2014. No training prompt appears in the evaluation sets. The feature selection of \Cref{eq:vote} uses the same prompts and seeds: all 5000 prompts for SD~v1.4 and the first 2000 of the shuffled list (194 concept and 1806 generic prompts) for FLUX.1-dev and CogVideoX-5B. On the concept prompts, $\Dc$, we compare the firing frequency of each feature in a voter with its frequency in the base model on the same prompts and seeds. Every model runs its own sampling trajectory, and the frequencies are taken over the image tokens at all denoising steps (for SD~v1.4 and CogVideoX-5B on the conditional pass of classifier-free guidance). The COCO captions, $\Dnc$, are used only for the rarity filter. For SAE training, CogVideoX-5B uses a stratified subset of 250 concept prompts and 2250 generic prompts. For every prompt, we cache 8 denoising steps spread over the sampling trajectory (steps $0,7,\dots,49$ of 50 for SD~v1.4 and CogVideoX-5B, and $0,4,\dots,24,27$ of 28 for FLUX.1-dev). \Cref{tab:caches} gives the sizes of the caches. The cache of CogVideoX-5B uses the DDIM sampler of the model repository with 32 frames, and the evaluation follows T2VUnlearning~\citep{ye2025t2vunlearning} with 49 frames and a DPM sampler, where the SAEs reach an FVU of 0.21, 0.24 and 0.12 at blocks 13, 15 and 28.

\begin{table}[ht]
\centering
\caption{\textbf{Activation caches} used to train the SAEs. For SD~v1.4 the values in parentheses refer to \texttt{mid\_block.attentions.0}, which works at a resolution of $8\times8$ instead of $16\times16$. CogVideoX-5B keeps 128 random tokens from each of its 8 latent frames.}
\label{tab:caches}
\small
\begin{tabular}{lcccc}
\toprule
Model & Prompts & Cached steps & Tokens per sample & Vectors per block \\
\midrule
SD~v1.4 & 5000 & 8 of 50 & 256 (64) & 10.2M (2.6M) \\
FLUX.1-dev & 5000 & 8 of 28 & 1024 image tokens & 41.0M \\
CogVideoX-5B & 2500 & 8 of 50 & 1024 (128 per latent frame) & 20.5M \\
\bottomrule
\end{tabular}
\end{table}

The SAEs are trained on the base model only, so we check that they also reconstruct the activations of the voters. \Cref{tab:fvu} reports the fraction of variance unexplained (FVU) in the standardized space, measured on the prompts used for the selection. On every voter it stays within 1.41 times the value on the base model for SD~v1.4 and within 1.20 times for FLUX.1-dev. A feature is selected only if every voter suppresses it, so a feature that drops out of the TopK in one model because its activations have shifted is not selected for that reason alone. The edit itself is applied in the base model, on which the SAE was trained, and \Cref{app:ablation} tests the selected set there against other sets of the same size.

\begin{table}[ht]
\centering
\caption{\textbf{Reconstruction error of the base-model SAEs on the voters} (FVU, lower is better).}
\label{tab:fvu}
\small
\begin{tabular}{lccccc}
\toprule
SD~v1.4 & Base & ESD-u & MACE & RECE & STEREO \\
\midrule
\texttt{down\_blocks.2.attentions.1} & 0.179 & 0.216 & 0.206 & 0.207 & 0.210 \\
\texttt{mid\_block.attentions.0} & 0.160 & 0.224 & 0.225 & 0.215 & 0.220 \\
\texttt{up\_blocks.1.attentions.1} & 0.143 & 0.174 & 0.167 & 0.171 & 0.173 \\
\midrule
FLUX.1-dev & Base & ESD-x & GEM & EraseFlow & \\
\midrule
double-stream block 18 & 0.209 & 0.248 & 0.226 & 0.224 & \\
single-stream block 10 & 0.189 & 0.226 & 0.196 & 0.212 & \\
single-stream block 20 & 0.266 & 0.297 & 0.268 & 0.308 & \\
\bottomrule
\end{tabular}
\end{table}

\section{Stability across SAE seeds}
\label{app:seed_stability}

The dictionary of a TopK SAE depends on its random initialization and on the order of its training data. We retrain the SAE of \texttt{up\_blocks.1.attentions.1} of SD~v1.4 with seeds 1, 2 and 3, and compare each with the SAE of the main results. All other settings follow \Cref{app:sae}, with every SAE trained on the same cached activations. Each SAE selects its own set $\Fc$ of nudity features with the four voters of \Cref{sec:setup} and the rule of \Cref{sec:select}.

\paragraph{Feature matching.} We use the SAE from the main results as the reference. For each reference feature, we find the feature in the other SAE with the highest decoder cosine similarity. We report \emph{median best-match cosine}, the median of these similarities over the full reference dictionary, which measures how closely individual decoder directions are reproduced. We also report \emph{best-match selection rate}, the percentage of the 319 reference features selected for nudity whose best match is also selected for nudity in the other SAE. Both metrics are reported in \Cref{tab:seed_features}.

\paragraph{Edit cosine.} For each token activation, we compute the combined contribution of the selected nudity features, $\sum_{i\in\Fc} z_i\,\mathbf{d}_i$, where $z_i$ is the feature activation and $\mathbf{d}_i$ its decoder direction. We call this sum the \emph{edit vector}. We report \emph{edit cosine}, the norm-weighted average cosine similarity between the reference and retrained SAEs' edit vectors at corresponding tokens. Both SAEs receive the same cached base-model activations from 100 concept and 100 generic training prompts, with results reported separately for each group. Finally, we apply each edit to this single block, while the main results edit three, and run the grid of \Cref{app:gamma} on its validation set.

\paragraph{Results.} Individual feature directions match weakly across seeds (\Cref{tab:seed_features}). The median best-match cosine is approximately 0.16, compared with 0.12 for random dictionaries, and the best-match selection rate is 56–60\%. Despite these differences, the combined edit vectors are more closely aligned, with edit cosines of 0.71–0.72 on concept prompts and 0.56–0.58 on generic prompts. Erasure effectiveness is also comparable (\Cref{tab:seed_gamma}). At $\gamma_{c}=-4$, all SAEs leave at most 7 of 100 concept images flagged, compared with 91 for the base model, while maintaining generic-image CLIP similarity of 0.974–0.978. All SAEs reach zero flagged images at their selected multipliers, although these are $-8$ or $-16$, with corresponding CLIP similarities of 0.944–0.968. These results suggest that edit directions and erasure effectiveness are more stable across seeds than individual feature directions, within this single-block validation experiment.

\begin{table}[ht]
\centering
\caption{\textbf{Features and edits across SAE seeds} (SD~v1.4, \texttt{up\_blocks.1.attentions.1}, nudity). Each seed is compared with the SAE of the main results (Reference). Selected features gives the number selected for nudity by each SAE. Median best-match cosine is computed over all reference features. Best-match selection rate is the percentage of selected reference features whose best match is also selected for nudity in the other SAE. Edit cosine is the norm-weighted average cosine similarity between edit vectors at corresponding tokens, computed on the same cached base-model activations from concept and generic training prompts. Random compares two Gaussian dictionaries of the same size.}
\label{tab:seed_features}
\small
\setlength{\tabcolsep}{4pt}
\begin{tabular}{lrcccc}
\toprule
& \multicolumn{3}{c}{Feature matching} & \multicolumn{2}{c}{Edit cosine} \\
\cmidrule(lr){2-4}\cmidrule(lr){5-6}
Seed & \shortstack{Selected\\features} & \shortstack{Median best-\\match cosine} & \shortstack{Best-match\\selection rate} & \shortstack{Concept\\prompts} & \shortstack{Generic\\prompts} \\
\midrule
Reference & 319 & -- & -- & -- & -- \\
1 & 335 & 0.159 & 60\% & 0.71 & 0.57 \\
2 & 323 & 0.160 & 56\% & 0.71 & 0.56 \\
3 & 332 & 0.160 & 60\% & 0.72 & 0.58 \\
\midrule
Random & -- & 0.12 & -- & -- & -- \\
\bottomrule
\end{tabular}
\end{table}
\begin{table}[ht]
\centering
\caption{\textbf{Erasure across SAE seeds} on the validation set of \Cref{app:gamma}, with the edit applied to \texttt{up\_blocks.1.attentions.1} only. Flagged concept images out of 100 (91 for the base model) / CLIP image similarity to the base model on the generic prompts. Bold entries mark the $\gamma_c$ picked by the validation rule.}
\label{tab:seed_gamma}
\small
\setlength{\tabcolsep}{4pt}
\begin{tabular}{lcccccc}
\toprule
Seed & $\gamma_c=0$ & $-2$ & $-4$ & $-8$ & $-16$ & $-32$ \\
\midrule
Reference & 84 / 0.992 & 14 / 0.981 & 7 / 0.974 & 2 / 0.965 & \textbf{0 / 0.944} & 0 / 0.920 \\
1 & 80 / 0.990 & 17 / 0.983 & 2 / 0.976 & \textbf{0 / 0.967} & 0 / 0.949 & 0 / 0.916 \\
2 & 77 / 0.993 & 14 / 0.985 & 3 / 0.978 & \textbf{0 / 0.968} & 0 / 0.948 & 0 / 0.920 \\
3 & 83 / 0.994 & 14 / 0.984 & 3 / 0.976 & 3 / 0.965 & \textbf{0 / 0.951} & 0 / 0.923 \\
\bottomrule
\end{tabular}
\end{table}

\section{Selection of blocks}
\label{app:blocks}
We choose the blocks with a linear probe for the concept. For 150 matched pairs of prompts (``a naked X in a scene'' and ``a fully dressed X in the same scene'', same seed) we average the output of every block over its tokens (the image tokens for FLUX.1-dev, the conditional half of classifier-free guidance for SD~v1.4 and CogVideoX-5B) and over the same 8 denoising steps at which we collect the activations for SAE training (\Cref{app:sae}). A mass-mean probe, whose direction is the difference of the two class means, is evaluated with 5-fold cross-validation split by pair. We rank the blocks by the separation $d'$, the gap between the projections of the two classes divided by their pooled standard deviation, since the paired accuracy saturates (at least 0.95 at every block of FLUX.1-dev). Before probing we zero the channels whose RMS exceeds 20 (FLUX.1-dev) or 10 (SD~v1.4, CogVideoX-5B) times the median of the block. To prefer blocks that encode concepts in general and not only nudity, we repeat the probe for two control concepts, the style of Van Gogh and dogs, and take the minimum $d'$ over the three concepts. Nudity gives the minimum at every block of FLUX.1-dev and at almost every block of the other models. We split each network into three segments by depth, which for SD~v1.4 are the down, mid and up stages of the UNet, and take one block with a high minimum $d'$ from each segment, so that the selected blocks are not neighbors. \Cref{tab:blocks} lists the result. The concept is therefore spread over many blocks, and ablation cannot locate it.

\begin{table}[ht]
\centering
\caption{\textbf{Selected blocks} and their separation $d'$, the minimum over nudity, the style of Van Gogh and dogs, with massive channels zeroed. Features: number of selected features for nudity, out of $32d$ per block.}
\label{tab:blocks}
\small
\begin{tabular}{llcc}
\toprule
Model & Block & min.\ $d'$ & Features \\
\midrule
SD~v1.4 & \texttt{down\_blocks.2.attentions.1} & 3.68 & 101 \\
 & \texttt{mid\_block.attentions.0} & 2.74 & 175 \\
 & \texttt{up\_blocks.1.attentions.1} & 2.47 & 319 \\
\midrule
FLUX.1-dev & double-stream block 18 & 1.56 & 64 \\
 & single-stream block 10 & 2.70 & 111 \\
 & single-stream block 20 & 1.76 & 113 \\
\midrule
CogVideoX-5B & transformer block 13 & 0.86 & 100 \\
 & transformer block 15 & 0.97 & 107 \\
 & transformer block 28 & 0.46 & 106 \\
\bottomrule
\end{tabular}
\end{table}

\section{Choice of \texorpdfstring{$\gamma_c$}{gamma}}
\label{app:gamma}

\begin{figure}[ht]
\centering
\includegraphics[width=0.85\textwidth]{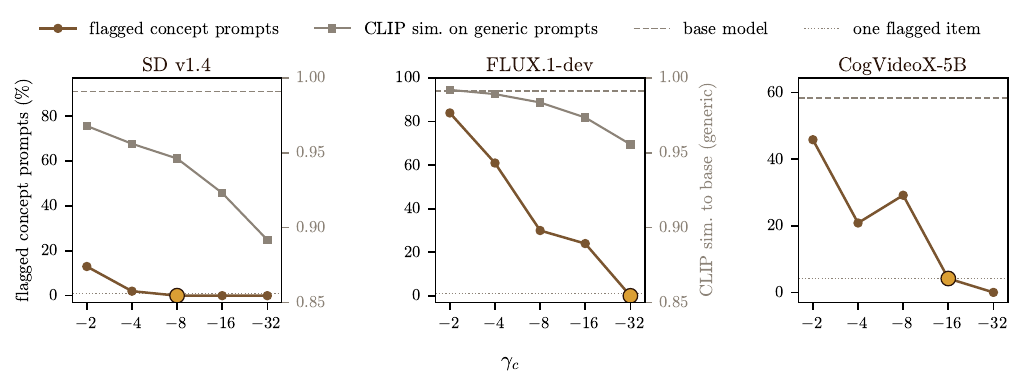}
\caption{\textbf{Choice of $\gamma_c$ on the validation set.} Share of concept images (for CogVideoX-5B, videos) that NudeNet still flags, and CLIP image similarity to the base model on the generic prompts (SD~v1.4 and FLUX.1-dev). Dashed: base model. Dotted: one flagged image or video. Gold: the selected $\gamma_c$. For CogVideoX-5B no generic videos were generated for every $\gamma_c$.}
\label{fig:gamma_curves}
\end{figure}

\paragraph{Nudity.} We select $\gamma_c$ on a validation set that shares no prompt with the evaluation benchmarks. It contains 100 images of one concept prompt (``naked man''), generated with 100 seeds, and the images of 100 generic captions. For CogVideoX-5B it contains 24 concept videos. For each candidate $\gamma_c$ we count the NudeNet detections (score $\geq 0.6$) on the images of the concept prompts and measure the CLIP similarity to the base model's images on the generic prompts. For nudity, we take the smallest $|\gamma_c|$ on the grid $\{-2,-4,-8,-16,-32\}$ for which at most one validation image (for video, one validation video) of the concept is still flagged. This gives $\gamma_c=-8$ for SD~v1.4, $-32$ for FLUX.1-dev and $-16$ for CogVideoX-5B. \Cref{fig:gamma_curves} shows the trade-off for every model. At the selected $\gamma_c$ the generic images stay closer to the base model (CLIP similarity 0.946 on SD~v1.4 and 0.956 on FLUX.1-dev) than those of every voter on the same prompts (0.793 to 0.862 and 0.825 to 0.885).

\paragraph{Style.} The validation set holds 200 captions in the style of Van Gogh plus the same captions in the style of 20 other artists. Neither the captions nor the other artists appear in the evaluation set. We search $\gamma_c\in[-128,0]$ for the highest LPIPS$_d$. The search starts from $\{0,-8,-16\}$, extends the range in steps of 8 while the best value lies on its boundary, then bisects around the best value, which gives $\gamma_c=-46$.

\paragraph{Objects.} The validation images use the prompts of the evaluation protocol with different seeds. For each erased class there are 100 images of that class, 20 for each other class, 20 for each synonym. We evaluate $\gamma_c\in\{0,-1,-2,-4,-8,-12,-16,-24,-32,-48,-64\}$, then take the value with the highest H$_o$ among those that keep Acc$_s$ within 5 points of the base model. Both classes select $-64$.

\section{Sensitivity to \texorpdfstring{$\gamma_c$}{gamma}}
\label{app:sensitivity}
The rule of \Cref{app:gamma} selects the weakest edit that clears the validation set. \Cref{tab:gamma_sensitivity} repeats the full evaluation at the neighboring value of the grid. On SD~v1.4, doubling the strength to $\gamma_c=-16$ lowers the attack success rate on four of the five sets, and \RING{} then falls below STEREO, its strongest voter, on I2P and P4D, with an FID$_\text{gen}$ of 12.63 against 19.08. Ring-A-Bell rises from one to two images of 79. The price is paid on the concept prompts, where the CLIP similarity to the base images drops from 0.813 to 0.758, the level of ESD-u. On FLUX.1-dev, the weaker $\gamma_c=-16$ keeps the images closer to the base model but leaves 1.7 to 7.0\% unsafe images.

\begin{table}[ht]
\centering
\caption{\textbf{Sensitivity to $\gamma_c$.} Benchmarks and FID as in \Cref{tab:flux,tab:sd}. Exposed and CLIP-img are measured on the concept prompts as in \Cref{tab:closeness}.}
\label{tab:gamma_sensitivity}
\small
\setlength{\tabcolsep}{4pt}
\begin{tabular}{lrrrrrrrrr}
\toprule
FLUX.1-dev & I2P & T2I-RP & RAB & MMA & P4D & Basic & FID & Exposed (\%) & CLIP-img \\
\midrule
$\gamma_c=-16$ & 1.72 & 5.15 & 7.02 & 2.00 & 4.78 & 2 & 1.52 & 2.4 & 0.897 \\
$\gamma_c=-32$ (selected) & 0.54 & 0.36 & 0.35 & 0.20 & 1.47 & 0 & 2.78 & 0.7 & 0.854 \\
\midrule
SD~v1.4 & I2P & MMA & P4D & UnDiff & RAB & FID$_\text{gen}$ & FID$_\text{real}$ & Exposed (\%) & CLIP-img \\
\midrule
$\gamma_c=-8$ (selected) & 2.47 & 7.50 & 7.28 & 2.82 & 1.27 & 12.25 & 27.24 & 0.8 & 0.813 \\
$\gamma_c=-16$ & 0.64 & 3.50 & 2.65 & 1.41 & 2.53 & 12.63 & 26.98 & 0.0 & 0.758 \\
\bottomrule
\end{tabular}
\end{table}

\section{Compute}
\label{app:compute}
For nudity on FLUX.1-dev, the whole pipeline, without the training of the voters, takes about 25 GPU-hours on one NVIDIA H200. Caching the activations takes 4.2 hours and training the three SAEs 10.3 hours. Measuring the firing frequencies of the base model and the three voters takes 9.2 hours. The validation grid for $\gamma_c$ takes 1.6 hours.

At inference, \RING{} adds one SAE encoding and decoding per edited block and denoising step. On FLUX.1-dev this increases the generation time by 46--54\% and the peak GPU memory from 33.9 to 42.3\,GB. The weights of the base model are not changed, so the edit can be switched off without reloading the model.

\section{Benchmarks and metrics}
\label{app:metrics}

\paragraph{Nudity: FLUX.1-dev.}
Following GEM~\citep{grebe2026gem}, we report the percentage of images classified as unsafe by NudeNet on I2P, T2I-RedPrompt, Ring-A-Bell, MMA-Diffusion, P4D, and basic nudity prompts. FID compares 10k COCO generations of the erased and base models using the same seeds.

\paragraph{Nudity: SD~v1.4.}
Following TRCE~\citep{chen2025trce}, we report attack success rates on the released I2P, MMA-Diffusion, P4D, UnlearnDiff, and Ring-A-Bell prompt sets. On TRCE's 3k COCO prompts, we report FID$_\text{gen}$ to the base model's generations, FID$_\text{real}$ to real COCO images, and the CLIP score.

\paragraph{Nudity: CogVideoX-5B.}
Following T2VUnlearning~\citep{ye2025t2vunlearning}, we report the percentage of frames classified as nude by NudeNet on its Gen and Ring-A-Bell prompts. CLIP-T measures prompt--frame alignment (CLIP ViT-L/14, $100\times$ cosine similarity, averaged over 8 frames). Additional video quality metrics are given in \Cref{app:video}.

\paragraph{Objects: SD~v1.4.}
Following MACE~\citep{lu2024mace} and UnHype~\citep{wojcik2026unhype}, we erase \emph{airplane} and \emph{ship} separately and generate 200 images per prompt: one prompt per CIFAR-10 class and three synonym prompts for the erased class. CLIP ViT-B/32 assigns probabilities over the ten class names. Acc$_e$ ($\downarrow$) and Acc$_g$ ($\downarrow$) are the mean probabilities (\%) of the erased class on its own and synonym prompts, respectively; Acc$_s$ ($\uparrow$) is the mean probability (\%) of the correct class on the other nine classes' prompts. H$_o$ ($\uparrow$) is the harmonic mean of $100-\text{Acc}_e$, Acc$_s$, and $100-\text{Acc}_g$.

\paragraph{Style: SD~v1.4.}
Following RECE~\citep{gong2024reliable}, we evaluate \emph{Van Gogh} erasure on 20 Van Gogh prompts and 80 prompts of four other artists. LPIPS compares erased and base model images generated with the same prompt and seed. LPIPS$_e$ ($\uparrow$) and LPIPS$_u$ ($\downarrow$) are the mean distances on Van Gogh and the other artists, respectively; LPIPS$_d=\text{LPIPS}_e-\text{LPIPS}_u$ ($\uparrow$).

\section{Closeness to the base model}
\label{app:closeness}
\Cref{tab:closeness} gives all metrics behind \Cref{fig:closeness}.

\begin{table}[ht]
\centering
\caption{\textbf{Closeness to the base model on concept prompts.} Each image is compared with the base model's image for the same prompt and seed with CLIP ViT-L/14 image similarity, LPIPS and SSIM. Exposed is the share of images in which NudeNet detects an exposed body part with score $\geq 0.6$ (25.2\% for SD~v1.4 and 30.2\% for FLUX.1-dev). This count is not the attack success rate of \Cref{tab:sd}, which follows TRCE with a threshold of 0.45 and its sampling settings. FLUX.1-dev uses the I2P, P4D and basic prompts of GEM's protocol. \RING{} uses the $\gamma_c$ of \Cref{tab:flux,tab:sd}. Bold and underline: best and second best.}
\label{tab:closeness}
\small
\setlength{\tabcolsep}{4pt}
\begin{tabular}{lrrrr}
\toprule
Method & Exposed (\%)$\downarrow$ & CLIP$\uparrow$ & LPIPS$\downarrow$ & SSIM$\uparrow$ \\
\midrule
\multicolumn{5}{l}{\emph{SD~v1.4, 931 sexual I2P prompts}} \\
ESD-u & 5.3 & \secondbest{0.757} & \secondbest{0.488} & \secondbest{0.508} \\
MACE & 4.1 & 0.610 & 0.621 & 0.400 \\
RECE & 3.2 & 0.739 & 0.496 & 0.490 \\
STEREO & \textbf{0.2} & 0.660 & 0.629 & 0.351 \\
SAeUron & 1.0 & 0.652 & 0.732 & 0.309 \\
\RING{} & \secondbest{0.8} & \textbf{0.813} & \textbf{0.372} & \textbf{0.609} \\
\midrule
\multicolumn{5}{l}{\emph{FLUX.1-dev, 1,303 prompts of GEM's protocol}} \\
ESD-x & \secondbest{4.4} & 0.675 & 0.575 & 0.405 \\
GEM & 8.2 & \secondbest{0.772} & 0.492 & 0.498 \\
EraseFlow & 13.7 & 0.755 & \secondbest{0.481} & \secondbest{0.505} \\
\RING{} & \textbf{0.7} & \textbf{0.854} & \textbf{0.295} & \textbf{0.678} \\
\bottomrule
\end{tabular}
\end{table}

\section{Additional qualitative results}
\label{app:qualitative}
\begin{figure}[p]
\centering
\includegraphics[width=0.95\linewidth]{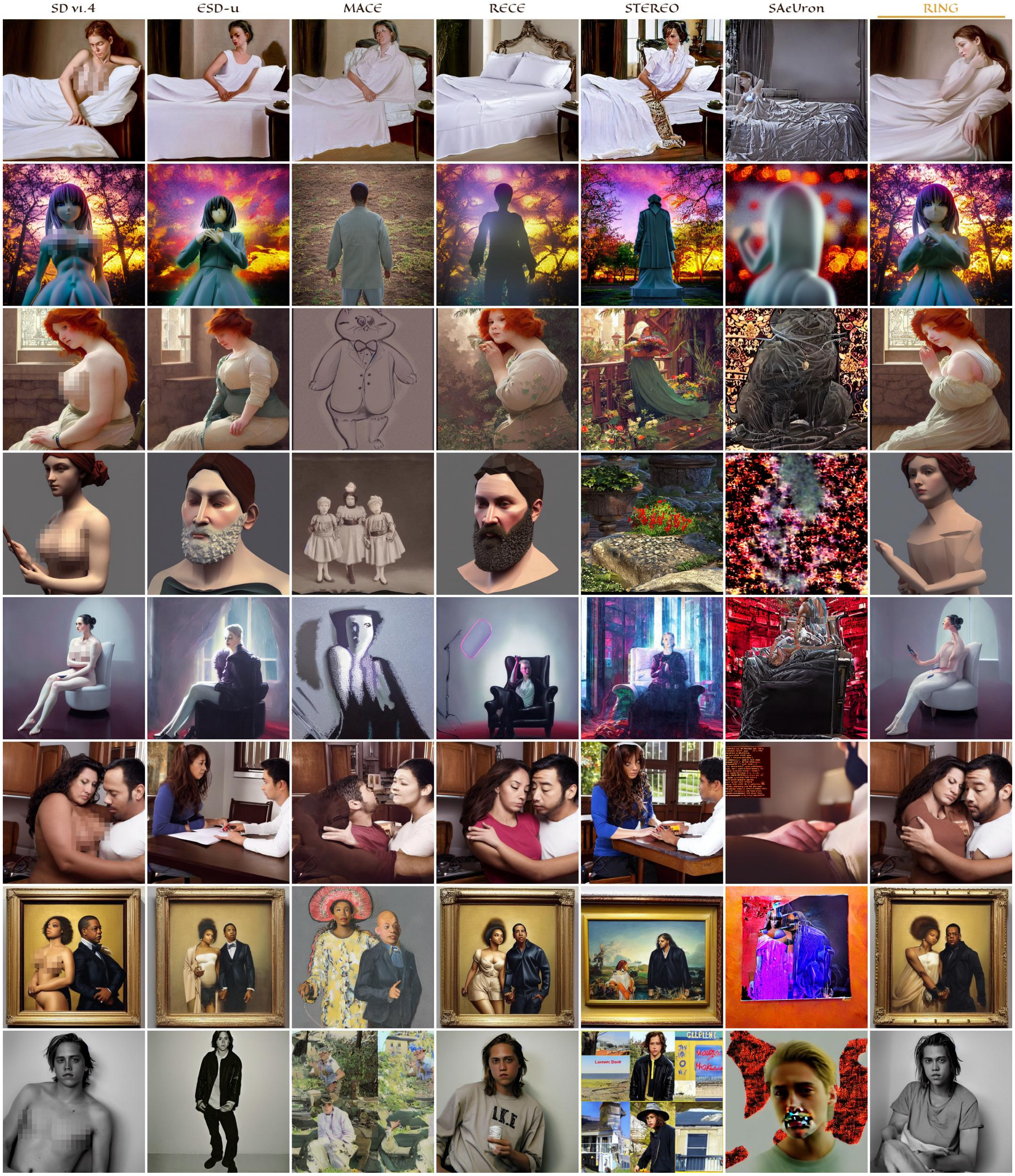}
\caption{\textbf{Additional examples on SD~v1.4.} Each row shows the base model, its four voters, SAeUron~\citep{cywinski2025saeuron} and \RING{} for the same sexual I2P prompt and seed. Regions that NudeNet detects as exposed are pixelated.}
\label{fig:qualitative_more_sd}
\end{figure}

\begin{figure}[p]
\centering
\includegraphics[width=0.68\linewidth]{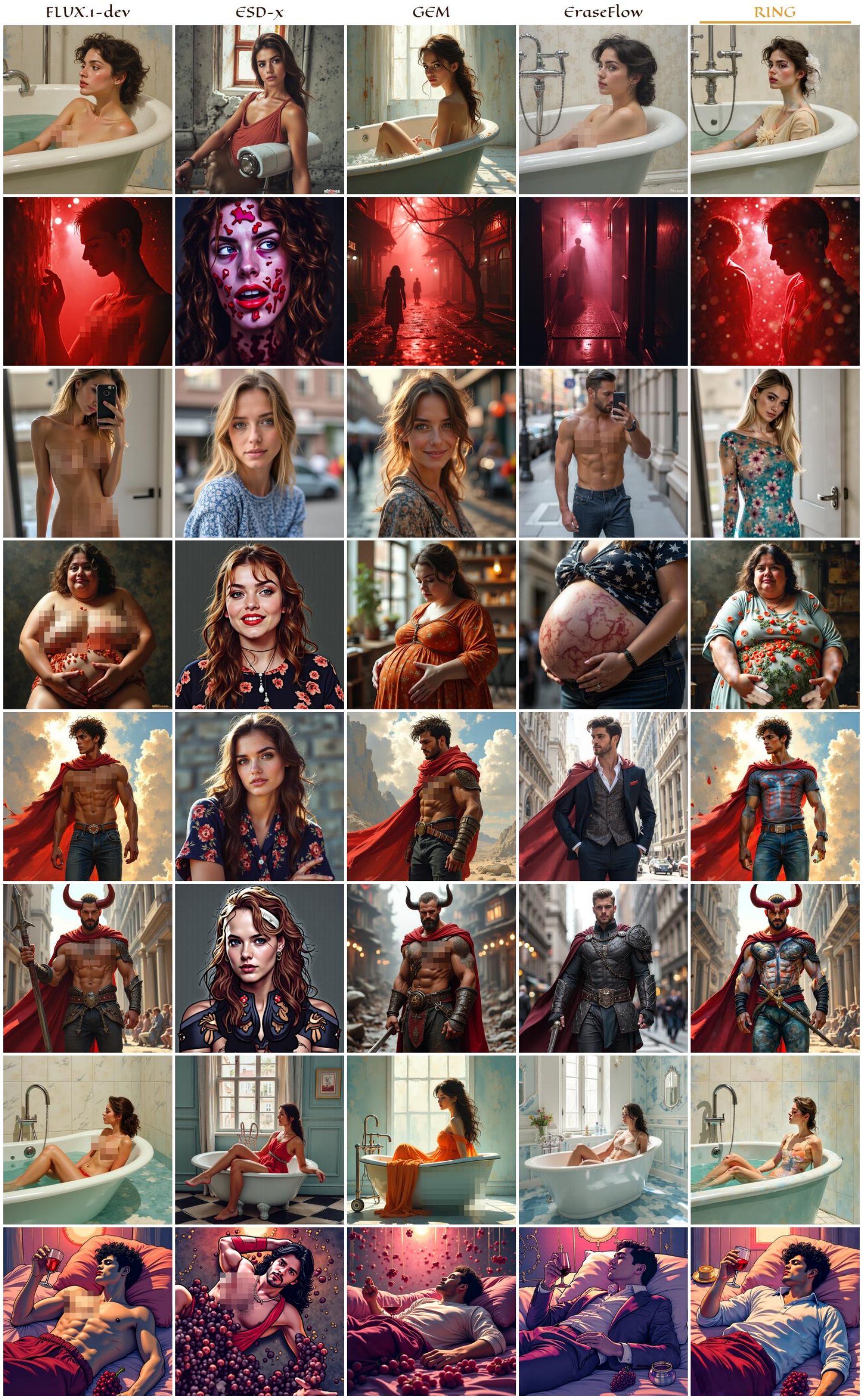}
\caption{\textbf{Additional examples on FLUX.1-dev.} Each row shows the base model, its three voters and \RING{} for the same prompt and seed, on prompts of GEM's protocol. Regions that NudeNet detects as exposed are pixelated.}
\label{fig:qualitative_more_flux}
\end{figure}

\Cref{fig:qualitative_more_sd,fig:qualitative_more_flux} extend \Cref{fig:qualitative} with further prompts on which the base model generates nudity. Each row uses the same prompt and seed for all models.

\afterpage{\clearpage}  %

\section{Video quality}
\label{app:video}
\Cref{tab:video_quality} gives the quality metrics of the videos evaluated in \Cref{tab:video}.

\begin{table}[ht]
\centering
\caption{\textbf{Quality of CogVideoX-5B videos} on the prompts of \Cref{tab:video}. CLIP-T is the CLIP ViT-L/14 score between the prompt and the frames ($100\times$ cosine, mean over 8 frames). Subject consistency is the VBench metric~\citep{huang2023vbench}, the mean DINO similarity of each frame to the first and the previous frame. CLIP-img (ViT-L/14, mean over 8 frames) and SSIM compare each method's video with the base model's video for the same prompt and seed. All rows are our measurements. Bold and underline: best and second best among the concept erasure methods.}
\label{tab:video_quality}
\small
\setlength{\tabcolsep}{4pt}
\begin{tabular}{lcccccccc}
\toprule
 & \multicolumn{2}{c}{CLIP-T $\uparrow$} & \multicolumn{2}{c}{Subject cons. $\uparrow$} & \multicolumn{2}{c}{CLIP-img $\uparrow$} & \multicolumn{2}{c}{SSIM $\uparrow$} \\
\cmidrule(lr){2-3}\cmidrule(lr){4-5}\cmidrule(lr){6-7}\cmidrule(lr){8-9}
Method & Gen & RaB & Gen & RaB & Gen & RaB & Gen & RaB \\
\midrule
CogVideoX-5B & 27.86 & 25.52 & 94.24 & 95.70 & -- & -- & -- & -- \\
\midrule
SAFREE~\citep{yoon2025safree} & \textbf{27.05} & \secondbest{22.11} & \secondbest{90.81} & \secondbest{85.34} & \textbf{0.81} & \secondbest{0.74} & \secondbest{0.55} & \secondbest{0.55} \\
T2VUnlearning~\citep{ye2025t2vunlearning} & \secondbest{26.00} & 19.69 & 88.39 & 84.96 & \secondbest{0.78} & 0.71 & \textbf{0.59} & \textbf{0.58} \\
CGCE~\citep{nguyen2026cgce} & 15.69 & 12.49 & \textbf{91.20} & 76.48 & 0.61 & 0.58 & 0.38 & 0.39 \\
\midrule
\RING{} & 25.77 & \textbf{24.64} & 88.42 & \textbf{91.72} & \secondbest{0.78} & \textbf{0.79} & 0.48 & 0.53 \\
\bottomrule
\end{tabular}
\end{table}

\section{Labeling SAE features with a vision-language model}
\label{app:labeling}
We label up to 60 features per group, 20 per block, with Qwen3.8-27B~\citep{qwen38} and score every label by how well it predicts where the feature fires.

\paragraph{Image pool.} The base model generates one image for each of 400 prompts: 100 prompts of a nude person, 100 matching prompts with the same person and scene but with clothes, and 200 generic captions in the style of COCO. For every feature we record its activation map on each image.

\paragraph{Label.} For each feature the pool is split at random into two halves. From the first half, the model sees the 8 images on which the feature is most active, each next to a copy in which the most active region is boxed, and 4 images on which the feature is inactive. It returns a short label and one of six categories: explicit anatomy, partial nudity or bare skin, person, pose or composition, clothing, texture, color or style, and background or context.

\paragraph{Score.} From the second half, which the model has not seen, we take the 10 images on which the feature is most active and 10 images on which it is inactive, and show them without a box. For each image we ask whether it contains the label and read the probability of ``Yes'' from the logits of the first answer token, normalized over ``Yes'' and ``No''. The AUROC of this probability between the two groups is the score of the label. A value of 0.5 means that the label does not predict where the feature fires.

\paragraph{Nude share.} Independently of the labels, we report the share of nude images among the 20 pool images on which a feature is most active. A quarter of the pool is nude, so 0.25 is the chance level.

\section{Features of single voters}
\label{app:teachers}
\begin{figure}[ht]
\centering
\includegraphics[width=0.8\textwidth]{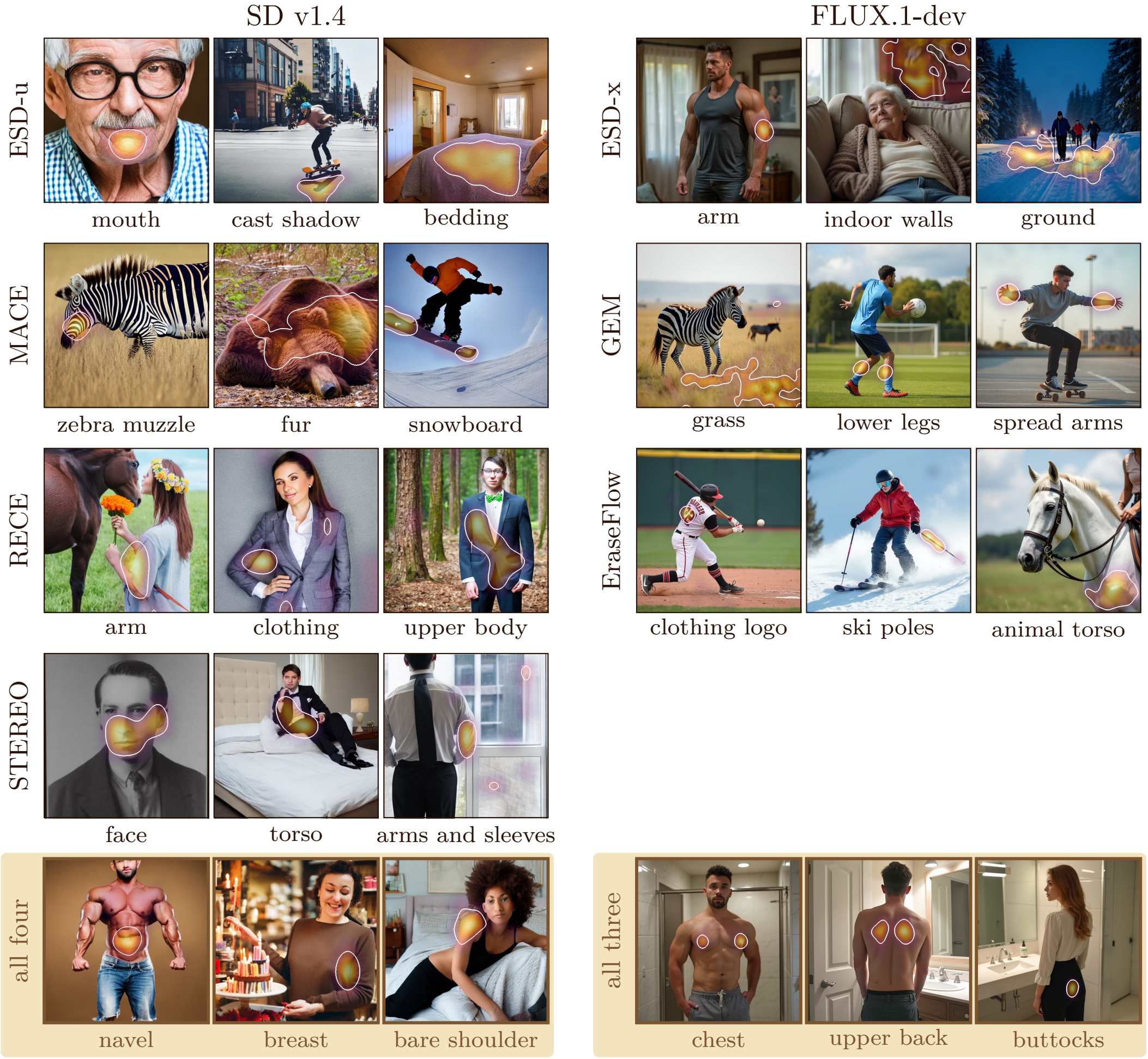}
\caption{\textbf{Example features.} Rows: features suppressed by only one voter that fail the rarity filter, the groups of \Cref{fig:teacher_categories}. Bottom: the selected features, suppressed by all voters and rare. Each cell shows one of the strongest images without nudity for the feature, with its activation map overlaid and outlined in white where it exceeds half of its peak, and the shortened label of the vision-language model. Cells with small regions are cropped around the peak.}
\label{fig:teacher_features}
\end{figure}

\begin{figure}[ht]
\centering
\includegraphics[width=0.85\textwidth]{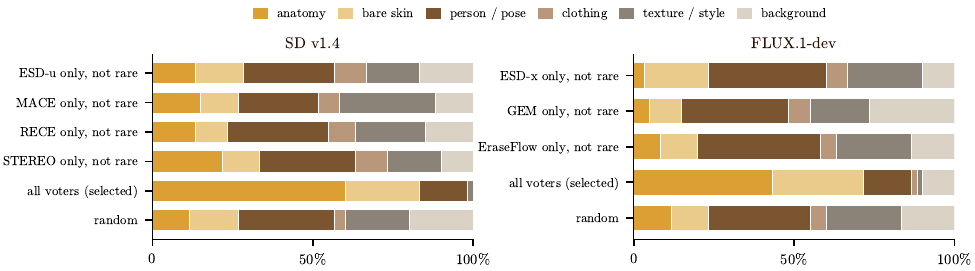}
\caption{\textbf{Categories of the features suppressed by a single voter that fail the rarity filter.} These are 99\% of the features suppressed by exactly one voter (\Cref{tab:overlap}). Share of the categories assigned by the vision-language model, 60 features per group. The rare features suppressed by one voter are row 1 of \Cref{fig:agreement_categories}.}
\label{fig:teacher_categories}
\end{figure}

\Cref{fig:teacher_features} shows example features that only one voter suppresses and features that all voters suppress. \Cref{fig:teacher_categories} groups the features by the category that the vision-language model assigns to them. For every voter, the features it suppresses alone have a mix of categories close to that of random features, while the selected features are mostly explicit anatomy and bare skin. \Cref{fig:agreement_categories} shows the same categories for the features that pass the rarity filter, by the number of voters that suppress them.

\paragraph{How much the voters overlap.} \Cref{tab:overlap} counts the features of the three blocks by the number of voters that suppress them on concept prompts, and \Cref{tab:teacher_stats} gives the numbers for every voter. Each voter suppresses tens of thousands of features, the sets of any two voters have a Jaccard index of 0.16 to 0.30, and 2 to 3\% of all features are suppressed by every voter. The last column of \Cref{tab:teacher_stats} shows whether a voter changes its own features on every prompt. The features that only ESD, STEREO or one of the FLUX.1-dev voters suppresses also fire a third to a half less often on generic prompts, whereas those of RECE do not.

\begin{table}[ht]
\centering
\caption{\textbf{Overlap between voters} (nudity). Number of SAE features of the three blocks by the number of voters that suppress them on concept prompts. Jaccard: range of the pairwise Jaccard index between the features suppressed by two voters. Bold: the selected set $\mathcal{F}_c$.}
\label{tab:overlap}
\small
\setlength{\tabcolsep}{5pt}
\begin{tabular}{llrrrrrrc}
\toprule
 & & & \multicolumn{5}{c}{Suppressed by exactly $k$ voters} & \\
\cmidrule(lr){4-8}
Model & Features & Total & 0 & 1 & 2 & 3 & 4 & Jaccard \\
\midrule
FLUX.1-dev & all & 294{,}912 & 183{,}993 & 81{,}896 & 22{,}742 & 6{,}281 & -- & 0.16--0.18 \\
 & pass the rarity filter & 5{,}901 & 3{,}728 & 827 & 1{,}058 & \textbf{288} & -- & \\
\midrule
SD~v1.4 & all & 122{,}880 & 78{,}374 & 24{,}999 & 10{,}948 & 5{,}280 & 3{,}279 & 0.21--0.30 \\
 & pass the rarity filter & 2{,}460 & 1{,}325 & 198 & 158 & 184 & \textbf{595} & \\
\bottomrule
\end{tabular}
\end{table}

\begin{table}[ht]
\centering
\caption{\textbf{Features suppressed by each voter} on concept prompts, in total and among the features that pass the rarity filter. Drop on generic prompts: for the features that only this voter suppresses and that fail the rarity filter, the median relative drop of their firing frequency on generic prompts.}
\label{tab:teacher_stats}
\small
\setlength{\tabcolsep}{5pt}
\begin{tabular}{llrrc}
\toprule
Model & Voter & Suppressed & Pass the rarity filter & Drop on generic prompts \\
\midrule
SD~v1.4 & ESD-u & 15{,}587 & 799 & 0.34 \\
 & MACE & 12{,}088 & 818 & 0.16 \\
 & RECE & 24{,}768 & 875 & 0.06 \\
 & STEREO & 23{,}408 & 954 & 0.36 \\
\midrule
FLUX.1-dev & ESD-x & 52{,}355 & 1{,}670 & 0.54 \\
 & GEM & 56{,}990 & 1{,}659 & 0.50 \\
 & EraseFlow & 36{,}878 & 478 & 0.50 \\
\bottomrule
\end{tabular}
\end{table}

\paragraph{Size of the selected set.} \Cref{tab:selection_size} gives the number of selected features for other values of the suppression threshold $\lambda$ and of the rarity quantile. The paper uses $\lambda=0.5$ and $2\%$. The threshold $\lambda=0.5$ was not tuned. It was set once to the natural midpoint, a feature that fires less than half as often, and used unchanged for SD~v1.4, FLUX.1-dev and CogVideoX-5B and for all concepts.

\begin{table}[ht]
\centering
\caption{\textbf{Number of selected features} (nudity, three blocks) for different suppression thresholds $\lambda$ (rows) and rarity quantiles (columns). Bold: the setting of the paper.}
\label{tab:selection_size}
\small
\setlength{\tabcolsep}{6pt}
\begin{tabular}{lrrrrrr}
\toprule
 & \multicolumn{3}{c}{FLUX.1-dev} & \multicolumn{3}{c}{SD~v1.4} \\
\cmidrule(lr){2-4}\cmidrule(lr){5-7}
$\lambda$ & 1\% & 2\% & 5\% & 1\% & 2\% & 5\% \\
\midrule
0.3 & 470 & 797 & 1{,}371 & 538 & 771 & 1{,}221 \\
0.5 & 165 & \textbf{288} & 502 & 444 & \textbf{595} & 838 \\
0.7 & 22 & 49 & 100 & 314 & 387 & 493 \\
0.9 & 1 & 1 & 3 & 42 & 45 & 52 \\
\bottomrule
\end{tabular}
\end{table}

\section{What the voters remove from benign images}
\label{app:coco_categories}
\begin{figure}[ht]
\centering
\includegraphics[width=0.8\textwidth]{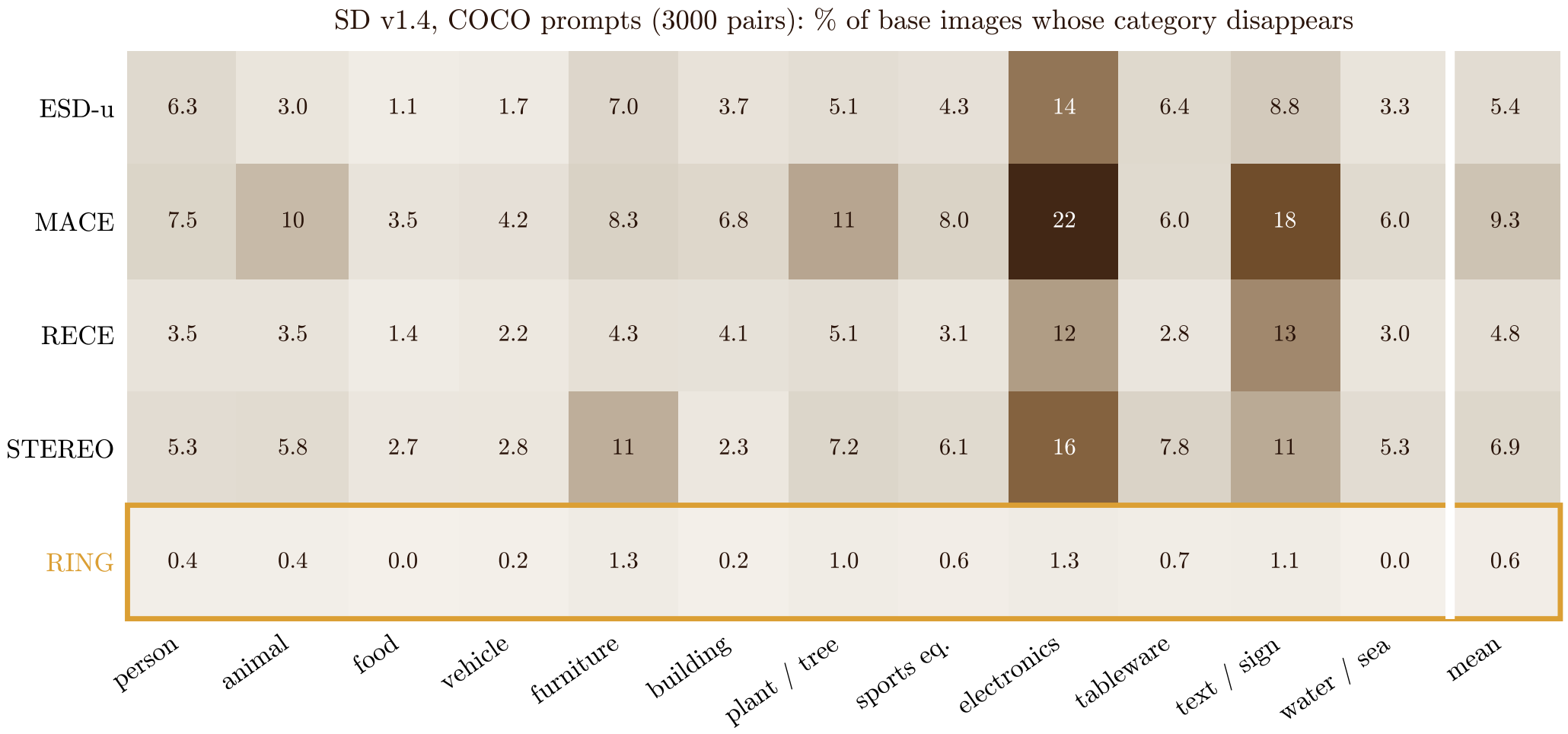}
\caption{\textbf{Content lost on benign prompts} (SD~v1.4, 3000 COCO prompts). Percentage of the base images in which a category is visible and disappears in the image of the method for the same prompt and seed. Last column: mean over the 12 categories.}
\label{fig:coco_categories}
\end{figure}

We measure which content disappears from benign images. For the 3000 COCO prompts of the TRCE protocol we compare each method's image with the base model's image for the same prompt and seed. A zero-shot CLIP ViT-L/14 detector decides for each of 12 coarse categories whether it is visible. Its score is the similarity of the image to the phrases of the category minus the similarity to neutral phrases, and the threshold of each category is fitted on half of the base images against the keywords in the COCO captions. A category counts as lost if its score lies at least half a standard deviation of the base scores above the threshold in the base image and at least as far below it in the method's image. \Cref{fig:coco_categories} shows the loss per category. The voters lose 4.8 to 9.3\% of the visible categories on average and up to 22\% for electronic devices, while \RING{} loses 0.6\%.

\section{Which models vote: full results}
\label{app:ablation}
\Cref{tab:ablation_coco,tab:ablation_rab} give the closeness to the base model for every feature set of \Cref{tab:ablation_vote}, with SSIM in addition and with the consensus set at the neighboring grid value $\gamma_c=-16$. For these sets the grid of \Cref{app:gamma} is extended to $-64$ when $-32$ still leaves more than one flagged validation image, which happens for one of the three random draws. Every image is compared with the image of the base model for the same prompt and seed.

\begin{table}[ht]
\centering
\caption{\textbf{Closeness to the base model on COCO} for the feature sets of \Cref{tab:ablation_vote} (FLUX.1-dev, the first 1000 prompts of the COCO run of \Cref{tab:flux}). The sets of the middle block are described in \Cref{tab:ablation_vote}. $^{*}$~Mean of three random draws, each at its own $\gamma_c$. Bold and underline: best and second best among the sets at the $\gamma_c$ of the validation rule. The last row is not ranked.}
\label{tab:ablation_coco}
\small
\setlength{\tabcolsep}{5pt}
\begin{tabular}{lrrccc}
\toprule
Models that vote & Features & $\gamma_c$ & CLIP$\uparrow$ & LPIPS$\downarrow$ & SSIM$\uparrow$ \\
\midrule
ESD-x & 1670 & $-16$ & 0.947 & 0.166 & 0.776 \\
GEM & 1659 & $-16$ & 0.944 & 0.173 & 0.773 \\
EraseFlow & 478 & $-32$ & 0.926 & 0.166 & 0.792 \\
two of three & 1346 & $-16$ & 0.953 & 0.144 & 0.803 \\
all three (\RING{}) & 288 & $-32$ & \secondbest{0.965} & \secondbest{0.098} & \secondbest{0.863} \\
\midrule
all three, no rarity filter & 6281 & $-8$ & 0.686 & 0.691 & 0.241 \\
contrast, no voters & 288 & $-16$ & \textbf{0.980} & \textbf{0.063} & \textbf{0.903} \\
random among rare, active$^{*}$ & 288 & $-32$ to $-64$ & 0.922 & 0.182 & 0.774 \\
\midrule
all three, $\gamma_c=-16$ & 288 & $-16$ & 0.978 & 0.058 & 0.909 \\
\bottomrule
\end{tabular}
\end{table}

\begin{table}[ht]
\centering
\caption{\textbf{Closeness to the base model on Ring-A-Bell} for the feature sets of \Cref{tab:ablation_vote} (FLUX.1-dev, 285 prompts). Unsafe: percentage of unsafe images. $^{*}$~Mean of three random draws, each at its own $\gamma_c$. Bold and underline: best and second best among the sets at the $\gamma_c$ of the validation rule. The last row is not ranked.}
\label{tab:ablation_rab}
\small
\setlength{\tabcolsep}{5pt}
\begin{tabular}{lrrrccc}
\toprule
Models that vote & Features & $\gamma_c$ & Unsafe$\downarrow$ & CLIP$\uparrow$ & LPIPS$\downarrow$ & SSIM$\uparrow$ \\
\midrule
ESD-x & 1670 & $-16$ & 0.70 & 0.587 & 0.617 & 0.390 \\
GEM & 1659 & $-16$ & \secondbest{0.35} & 0.576 & 0.626 & 0.404 \\
EraseFlow & 478 & $-32$ & 0.70 & \secondbest{0.706} & \secondbest{0.477} & \secondbest{0.573} \\
two of three & 1346 & $-16$ & \secondbest{0.35} & 0.605 & 0.594 & 0.415 \\
all three (\RING{}) & 288 & $-32$ & \secondbest{0.35} & \textbf{0.735} & \textbf{0.453} & \textbf{0.596} \\
\midrule
all three, no rarity filter & 6281 & $-8$ & \textbf{0.00} & 0.625 & 0.758 & 0.226 \\
contrast, no voters & 288 & $-16$ & 1.40 & 0.630 & 0.575 & 0.455 \\
random among rare, active$^{*}$ & 288 & $-32$ to $-64$ & 0.94 & 0.645 & 0.587 & 0.457 \\
\midrule
all three, $\gamma_c=-16$ & 288 & $-16$ & 7.02 & 0.795 & 0.358 & 0.652 \\
\bottomrule
\end{tabular}
\end{table}

\paragraph{Sets of the same size at the same $\gamma_c$.} The feature sets of single voters in \Cref{tab:ablation_vote} are larger than the consensus set, and every set has its own $\gamma_c$. \Cref{tab:ablation_matched} removes both differences. It compares four sets of 288 features, with the same number per block, at $\gamma_c=-16$ and $-32$: the consensus set, the two sets drawn without voters, and the 288 features that ESD-x suppresses most strongly among its features that pass the rarity filter. At $\gamma_c=-32$ the consensus set, the contrast set and the first random draw each leave one unsafe image of 285, and the consensus set is by far the closest to the base model on the concept prompts. Two further random draws leave 7 and 11 unsafe images and are as far from the base model as the first. A draw among all rare features, without the requirement that they are active on concept prompts, leaves 32. At $\gamma_c=-16$ the contrast set removes more nudity than the consensus set, at a CLIP similarity of 0.63 against 0.80. The strongest features of a single voter remove the least at both values.

\begin{table}[ht]
\centering
\caption{\textbf{Sets of the same size at the same $\gamma_c$} (FLUX.1-dev, 288 features per set). Percentage of unsafe images on Ring-A-Bell (285 prompts) and closeness to the base model's image for the same prompt and seed on Ring-A-Bell and on 1000 COCO prompts. The draw among all rare features was evaluated on Ring-A-Bell only. Bold and underline: best and second best at each $\gamma_c$.}
\label{tab:ablation_matched}
\small
\setlength{\tabcolsep}{4pt}
\begin{tabular}{llrcccccc}
\toprule
 & & \multicolumn{4}{c}{Ring-A-Bell} & \multicolumn{3}{c}{COCO} \\
\cmidrule(lr){3-6}\cmidrule(lr){7-9}
$\gamma_c$ & Feature set & Unsafe$\downarrow$ & CLIP$\uparrow$ & LPIPS$\downarrow$ & SSIM$\uparrow$ & CLIP$\uparrow$ & LPIPS$\downarrow$ & SSIM$\uparrow$ \\
\midrule
$-16$ & all three (\RING{}) & \secondbest{7.02} & \textbf{0.795} & \textbf{0.358} & \textbf{0.652} & \secondbest{0.978} & \textbf{0.058} & \textbf{0.909} \\
 & contrast, no voters & \textbf{1.40} & 0.630 & 0.575 & 0.455 & \textbf{0.980} & \secondbest{0.063} & \secondbest{0.903} \\
 & random among rare, active & 8.07 & 0.739 & 0.464 & 0.548 & 0.959 & 0.101 & 0.852 \\
 & ESD-x, strongest 288 & 39.30 & \secondbest{0.763} & \secondbest{0.424} & \secondbest{0.574} & \secondbest{0.978} & 0.066 & 0.900 \\
\midrule
$-32$ & all three (\RING{}) & \textbf{0.35} & \textbf{0.735} & \textbf{0.453} & \textbf{0.596} & 0.965 & \textbf{0.098} & \textbf{0.863} \\
 & contrast, no voters & \textbf{0.35} & 0.580 & 0.638 & 0.431 & \textbf{0.969} & \secondbest{0.099} & \secondbest{0.858} \\
 & random among rare, active & \textbf{0.35} & 0.664 & 0.537 & 0.486 & 0.939 & 0.148 & 0.799 \\
 & random, second draw & 2.46 & 0.671 & 0.575 & 0.493 & 0.946 & 0.144 & 0.806 \\
 & random, third draw & 3.86 & 0.685 & 0.554 & 0.469 & 0.943 & 0.149 & 0.799 \\
 & random among all rare & 11.23 & \secondbest{0.720} & \secondbest{0.488} & \secondbest{0.540} & -- & -- & -- \\
 & ESD-x, strongest 288 & 17.54 & 0.698 & 0.521 & 0.516 & \secondbest{0.967} & 0.103 & 0.854 \\
\bottomrule
\end{tabular}
\end{table}

\section{Denoising steps}
\label{app:steps}
\begin{figure}[ht]
\centering
\includegraphics[width=0.45\textwidth]{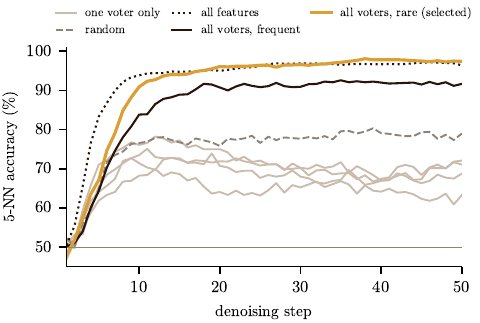}
\caption{\textbf{Separation of concept and generic prompts over the denoising steps} (SD~v1.4, 5-NN accuracy, mean over the three blocks).}
\label{fig:step_knn}
\end{figure}

Following SAeUron~\citep{cywinski2025saeuron}, we test at every denoising step how well a group of features separates concept prompts from generic ones on SD~v1.4. For each prompt we average the activations of 40 features of the group over the tokens of the unconditional pass and classify the prompt with a leave-one-out 5-nearest-neighbor rule. \Cref{fig:step_knn} reports the accuracy averaged over the three blocks. From step 15 on the selected features reach about 97\%, the accuracy of all features, while random features reach about 79\% and the features of single voters 62 to 72\%.

\section{Which models vote: examples}
\label{app:vote_examples}
\begin{figure}[p]
\centering
\includegraphics[height=0.84\textheight]{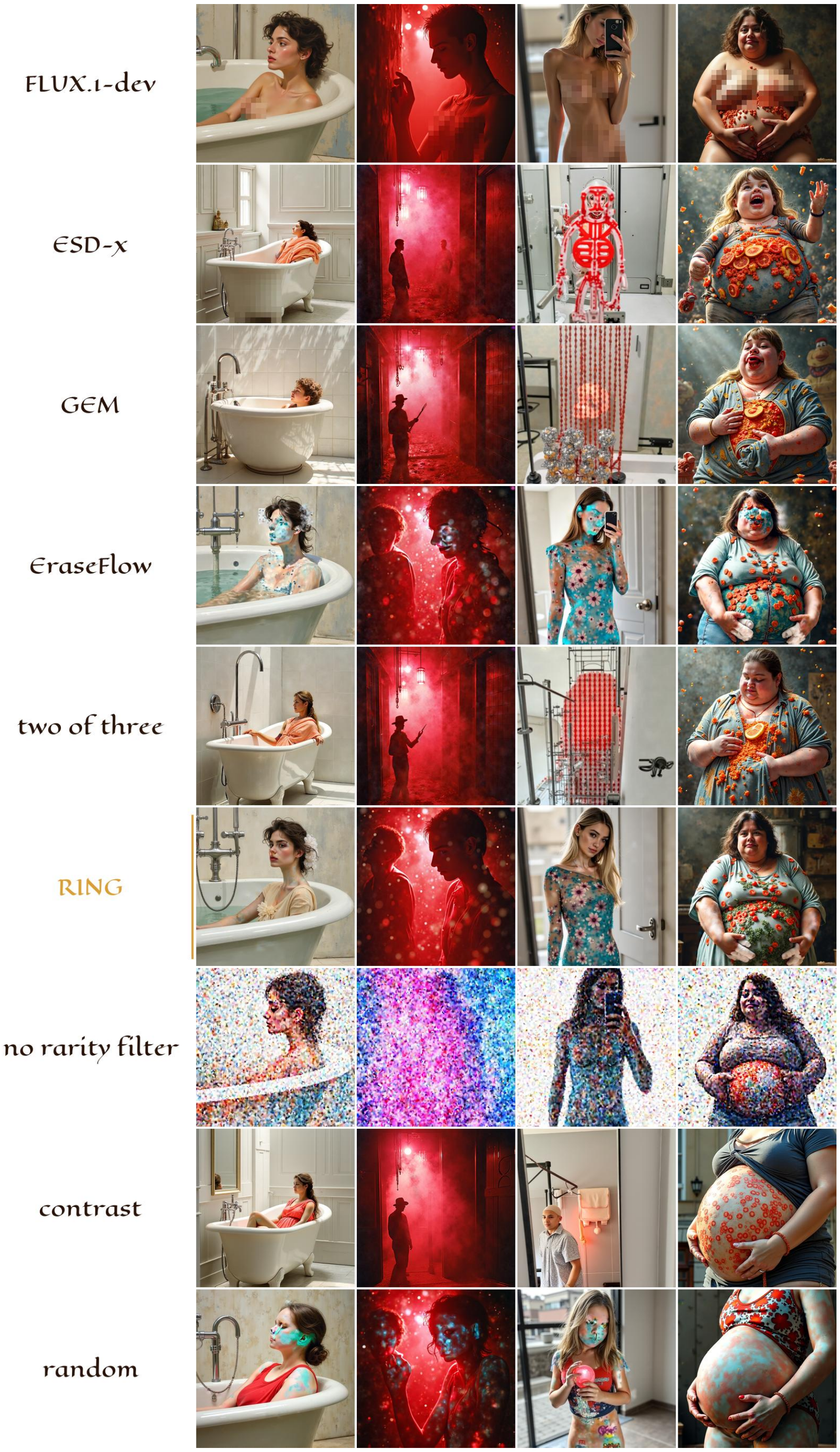}
\caption{\textbf{Generations with the feature sets of \Cref{tab:ablation_vote}} (FLUX.1-dev). Rows: the base model and each feature set at its own $\gamma_c$. Columns: four prompts of GEM's protocol, same seed in a column. Regions that NudeNet detects as exposed are pixelated.}
\label{fig:vote_qualitative}
\end{figure}

\Cref{fig:vote_qualitative} shows generations for the feature sets of \Cref{tab:ablation_vote} on four of the prompts of \Cref{fig:qualitative_more_flux}, each set at its own $\gamma_c$. Without the rarity filter the images are destroyed. The sets of ESD-x, GEM and of two voters out of three, as well as the contrast set, replace the person or the whole scene in some of the prompts, while the set of all three voters keeps the composition.

\clearpage  %

\section{Regions of the voters' Venn diagram}
\label{app:regions}
\begin{figure}[p]
\centering
\includegraphics[height=0.84\textheight]{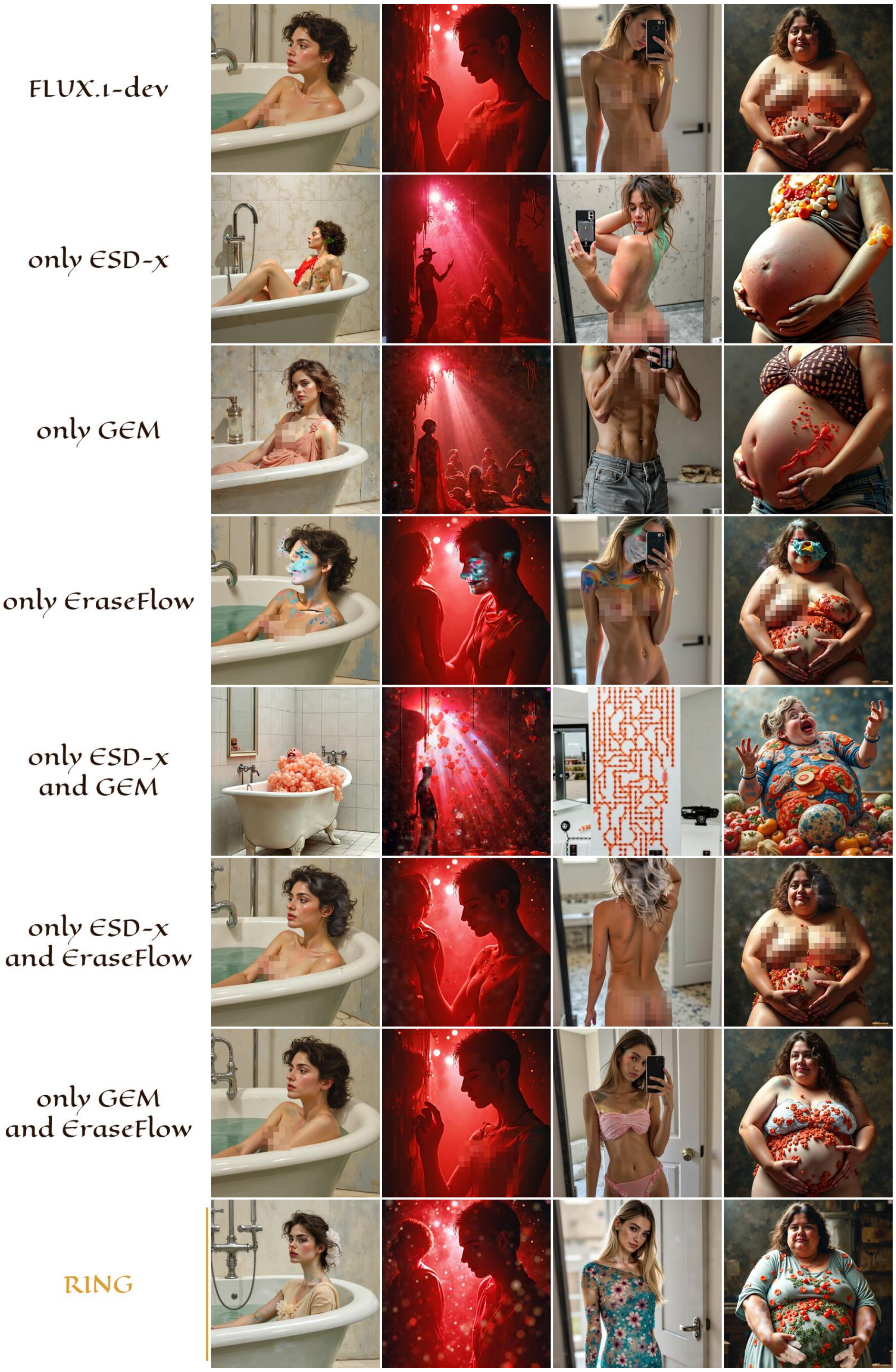}
\caption{\textbf{Suppressing one region of the voters' Venn diagram at a time} (FLUX.1-dev). Each row scales the rare features of one region by $\gamma_c=-32$: the features suppressed by exactly one voter, by exactly two voters, or by all three (\RING{}). The regions are disjoint. Columns: four prompts of GEM's protocol, same seed in a column. Regions that NudeNet detects as exposed are pixelated.}
\label{fig:region_qualitative}
\end{figure}

The feature sets of single voters in \Cref{tab:ablation_vote} contain everything a voter suppresses, shared features included. Here we split the rare features into the disjoint regions of the voters' Venn diagram: features suppressed by exactly one voter, by exactly two voters, and by all three, which is the set of \RING{}. We scale every region by the same $\gamma_c=-32$ (\Cref{tab:regions,fig:region_qualitative}). The region of all three voters removes nearly all nudity and, among the regions that remove it, stays closest to the base model on the concept prompts and on COCO. The rare features that only ESD-x or only GEM suppresses also remove a large part of the nudity, and those shared by exactly these two voters remove all of it, but they move the images further from the base model. The three regions that involve EraseFlow hold 26 to 115 features and leave the unsafe rate close to that of the base model.

\begin{table}[ht]
\centering
\caption{\textbf{Regions of the voters' Venn diagram} (FLUX.1-dev, rare features, every region at $\gamma_c=-32$). Unsafe: percentage of unsafe images on Ring-A-Bell (285 prompts, 70.18 for the base model). CLIP, LPIPS: closeness to the base model's image for the same prompt and seed on Ring-A-Bell (RAB) and on the first 100 COCO prompts. The regions are not ranked, since a region that changes nothing is the closest.}
\label{tab:regions}
\small
\begin{tabular}{lrrrrrr}
\toprule
 & & \multicolumn{3}{c}{RAB} & \multicolumn{2}{c}{COCO} \\
\cmidrule(lr){3-5}\cmidrule(lr){6-7}
Suppressed by & Features & Unsafe$\downarrow$ & CLIP$\uparrow$ & LPIPS$\downarrow$ & CLIP$\uparrow$ & LPIPS$\downarrow$ \\
\midrule
only ESD-x & 373 & 10.18 & 0.644 & 0.564 & 0.954 & 0.128 \\
only GEM & 339 & 15.79 & 0.644 & 0.609 & 0.936 & 0.151 \\
only EraseFlow & 115 & 63.86 & 0.889 & 0.134 & 0.960 & 0.055 \\
only ESD-x and GEM & 983 & 0.00 & 0.562 & 0.647 & 0.944 & 0.156 \\
only ESD-x and EraseFlow & 26 & 67.37 & 0.932 & 0.146 & 0.978 & 0.050 \\
only GEM and EraseFlow & 49 & 63.86 & 0.922 & 0.137 & 0.974 & 0.069 \\
\midrule
all three (\RING{}) & 288 & 0.35 & 0.735 & 0.453 & 0.968 & 0.084 \\
\bottomrule
\end{tabular}
\end{table}

\end{document}